\documentclass{article}

\PassOptionsToPackage{numbers, compress}{natbib}
 \usepackage[main, final]{neurips_2026}
\usepackage[utf8]{inputenc} % allow utf-8 input
\usepackage[T1]{fontenc}    % use 8-bit T1 fonts
\usepackage{hyperref}       % hyperlinks
\usepackage{url}            % simple URL typesetting
\usepackage{booktabs}       % professional-quality tables
\usepackage{amsfonts}       % blackboard math symbols
\usepackage{nicefrac}       % compact symbols for 1/2, etc.
\usepackage{microtype}      % microtypography
\usepackage{xcolor}         % colors
\usepackage{amsmath}
\DeclareMathOperator*{\argmin}{arg\,min}
\usepackage{algorithm}
\usepackage{algpseudocode}
\usepackage{graphicx}
\usepackage{booktabs}
\usepackage{multirow} 
\usepackage{wrapfig}
\usepackage{subcaption}
\title{Accelerating Neural Network Training with Augmented Koopman Dynamics}

\author{%
  Jingyi Huang$^\dagger$ \qquad
  Keyan Miao$^{\dagger\ddagger}$ \qquad
  Kostas Margellos$^{\dagger\diamond}$ \qquad
  Paul Goulart$^\dagger$ \\[0.5em]
  $^\dagger$University of Oxford \qquad
  $^\ddagger$ETH Zürich \qquad
  $^\diamond$National and Kapodistrian University of Athens \\
  \texttt{\{jingyi.huang, kostas.margellos, paul.goulart\}@eng.ox.ac.uk},\;
  \texttt{kemiao@ethz.ch}
}

\begin{document}

\maketitle
\begin{abstract}
   Neural network training can be viewed as a discrete-time dynamical system whose trajectory can be learned and extrapolated to reduce the cost of repeated backpropagation. Koopman operator theory, which represents nonlinear dynamics as linear evolution in a space of observables, has been used for this purpose, but prior approaches model network parameters alone. This provides an incomplete state description for modern optimisers, whose updates depend on momentum and adaptive gradient statistics. We propose a training acceleration method based on augmented Koopman dynamics, in which the state comprises both model parameters and optimiser internal states. We estimate a strided, multi-step Koopman operator from training snapshots taken every $d$ iterations, thereby suppressing high-frequency fluctuations induced by mini-batch training and reducing snapshot storage. The learned linear model jointly extrapolates parameters and optimiser states, bypassing an adaptively chosen number of backpropagation steps. A safeguarding mechanism evaluates candidates over multiple horizons on a freshly sampled training mini-batch and accepts only candidates that outperform the most recent backpropagation iterate on that mini-batch. We instantiate the method for SGD with momentum, AdaDelta, Adam, and AdamW. Experiments on MNIST, CIFAR-10, and ImageNet-1K demonstrate substantial reductions in backpropagation steps and wall-clock training time while maintaining or improving final model performance.

   % \textcolor{blue}{KY: Neural network training can be viewed as a discrete-time dynamical system whose trajectory can be learned and extrapolated to reduce the cost of repeated backpropagation. Koopman operator theory, which represents nonlinear dynamics as linear evolution in a space of observables, has been used for this purpose, but existing approaches model the parameters alone. This is an incomplete state description for modern optimisers, whose updates depend on momentum and adaptive gradient statistics. We propose a training acceleration method based on augmented Koopman dynamics, in which the state comprises both model parameters and optimiser internal states. We estimate a strided, multi-step Koopman operator from snapshots taken every d iterations; the stride suppresses high-frequency mini-batch noise and reduces snapshot storage. The learned linear model jointly extrapolates parameters and optimiser states, bypassing an adaptively chosen number of backpropagation steps. A safeguarding mechanism evaluates candidates over multiple horizons on a freshly sampled training mini-batch and never accepts one that underperforms the most recent backpropagation iterate. We instantiate the method for SGD with momentum, AdaDelta, Adam and AdamW. On MNIST, CIFAR-10 and ImageNet-1K, it reduces the end-to-end wall-clock time to reach the optimiser’s best training loss by up to 66\%, including all Koopman overhead, while matching or improving final performance.}

  \end{abstract}

% augmented dynamics (more accurate dynamics, while keep the dimension low)
% Stride (eliminate the randomness (LPF), and reduce the memory requirement)
% Safeguarding mechanism -- can be considered as convergence guarantee no worse than the classical one. 

\section{Introduction}

%\textcolor{blue}{KY: Introduce DNN and optimisers in time order, e.g. SGD first, then with momentum, RMSprop, then AdaGrad, AdaDelta, Adam, and its variants, AdamW, AMSGrad... After this, introduce dymical system perspective, then Koopman.. and related work/gap/motivation, in the end, state our contributions.}

Deep neural networks (DNNs) have achieved remarkable success across a wide range of applications, but their training remains computationally demanding, especially at scale. Standard training repeatedly computes gradients through backpropagation \cite{rumelhart1986backpropagation} and updates model parameters using stochastic gradient descent (SGD) \cite{robbins1951stochastic, hinton2012minibatch} or its variants. Many techniques have been developed to improve optimisation efficiency, including learning rate scheduling and momentum-based methods \cite{SGD_M}, as well as adaptive gradient methods such as AdaGrad \cite{duchi2011Adagrad}, RMSProp \cite{hinton2012rms}, and AdaDelta \cite{Adadelta2012}, which adjust learning rates on a per-parameter basis. Building on these ideas, Adam \cite{Adam2015iclr} combines momentum-style first-moment estimation with adaptive second-moment estimation, leading to robust empirical performance with relatively limited hyperparameter tuning, and has inspired a range of variants such as AMSGrad \cite{AMSGrad} and AdamW \cite{AdamW}. In addition to these first-order methods, second-order approaches \cite{martens2010deep}, which exploit curvature information in the loss landscape, have also been explored to accelerate convergence. Despite these developments, the training of DNNs remains computationally intensive, particularly for large-scale models, making the improvement of optimisation efficiency a continuing challenge.
% \begin{wrapfigure}{r}{0.58\textwidth}
%     \centering

%     \begin{subfigure}{0.48\linewidth}
%         \centering
%         \includegraphics[width=\linewidth]{img/loss_comparison_runtime_cifar_alex_adam.pdf}

%         % \caption{First figure.}
%         \label{fig:first}
%     \end{subfigure}
%     \hfill
%     \begin{subfigure}{0.48\linewidth}
%         \centering
%         \includegraphics[width=\linewidth]{img/CIFAR_alexnet_adam_acc_runtime.pdf}

%         % \caption{Second figure.}
%         \label{fig:second}
%     \end{subfigure}

%     \caption{Results on CIFAR-10 using AlexNet with Adam.}
%     \label{fig:intro_cifar_alexnet_adam}

% \end{wrapfigure}
Rather than viewing optimisation purely as a sequence of local parameter updates, an alternative perspective is to interpret the training process as a dynamical system. Under this view, the parameters of a DNN evolve along a trajectory in a high-dimensional space induced by the chosen optimisation algorithm, and the training procedure can be studied through the evolution of this trajectory over time. Such dynamical systems perspectives have been used to analyse the behavior of gradient-based optimisation methods, particularly through continuous-time limits and variational formulations that characterise their convergence and acceleration properties \cite{su2016differential, wibisono2016variational}. This viewpoint provides a global perspective that raises the possibility of modeling and exploiting the evolution of training trajectories directly.\\
% In deep learning, neural network training is typically based on iterative gradient-based optimisation methods, where gradients are computed through backpropagation \cite{rumelhart1986backpropagation}. Representative optimisation methods include Adam \cite{Adam2015iclr}, AdamW \cite{AdamW}, SGD with momentum\cite{SGD_M}, and AdaDelta \cite{Adadelta2012}. This iterative process can be interpreted as a discrete-time dynamical system: at each optimisation step, the network parameters evolve along a trajectory in parameter space. This trajectory is determined by the loss function, the optimiser, the network architecture, and the training data. This perspective raises the question of whether the dynamics of the parameter trajectory can be learned, enabling direct prediction of future parameter states and skipping some backpropagation steps to accelerate training, by learning an explicit dynamical model of the training process. Such a model enables the prediction of future parameter states, potentially reducing the reliance on repeated gradient-based updates.
Learning such dynamics involves two  %\textcolor{blue}{KY: do they have to be competing? can koopman resolve this `competence'? If not, maybe just say `two objectives'} 
objectives. First, the learned dynamical model must be computationally efficient, so that propagating the parameter trajectory forward is faster than performing the corresponding backpropagation steps. Second, the learned dynamics must be sufficiently accurate to approximate the true optimisation trajectory and to preserve descent along the loss landscape, rather than producing unstable or divergent parameter updates. These requirements motivate the use of Koopman Operator Theory.
% Introduce the KOT briefly and their advantage and disadvantage
%PJG: the next sentence sort of repeats the one above - resolved.
The Koopman operator \cite{Mezic2005, Rowleyetal2009DMD,Budisicetal2012applied_koopman, Williamsetal2015EDMD, brunton2021modernkoopmantheorydynamical} provides a linear framework for representing nonlinear dynamical systems by lifting the dynamics into a higher-dimensional space. This linearity enables efficient state propagation through matrix multiplication, potentially reducing computational cost compared to gradient-based training methods such as backpropagation. However, leveraging the Koopman framework to model modern optimisation algorithms remains challenging.
\begin{wrapfigure}{r}{0.58\textwidth}
    \centering

    \begin{subfigure}{0.48\linewidth}
        \centering
        \includegraphics[width=\linewidth]{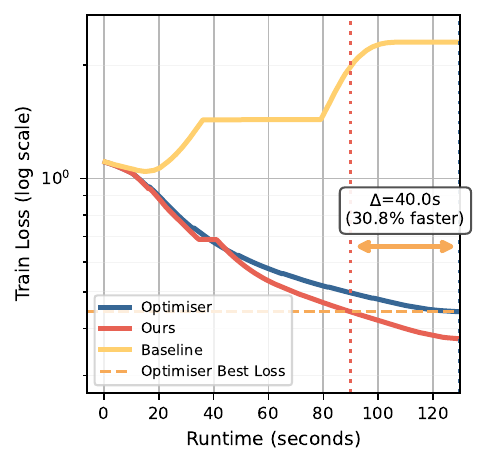}

        % \caption{First figure.}
        \label{fig:first}
    \end{subfigure}
    \hfill
    \begin{subfigure}{0.48\linewidth}
        \centering
        \includegraphics[width=\linewidth]{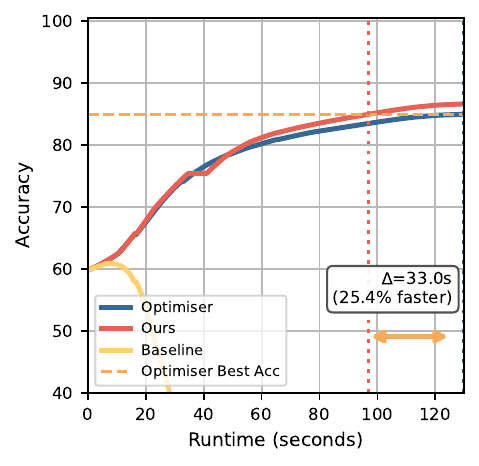}

        % \caption{Second figure.}
        \label{fig:second}
    \end{subfigure}

    \caption{Results on CIFAR-10 using AlexNet with Adam.}
    \label{fig:intro_cifar_alexnet_adam}

\end{wrapfigure}
\paragraph{Related work and Gap}
Recent work has used Koopman operator theory to improve and analyse machine learning systems, including network pruning \cite{redman2022pruning}, explainability \cite{Redman2024Identifying}, and neural-network training dynamics \cite{koopman_nn_analysis}. Most relevant to this work, Koopman-based training acceleration views optimisation as a dynamical system and applies Dynamic Mode Decomposition (DMD) to parameter trajectories \cite{redman2020kot, tano2020dmd, wang2026iclr}, yielding finite-dimensional predictors for future network parameters. More broadly, linear extrapolation of training trajectories has also been explored as a means of accelerating large language model post-training, particularly reinforcement learning with verifiable rewards (RLVR) \cite{wei2026needminimalrlvrtraining,wang2026lineardynamicsrlvrtraining}. Within Koopman-based training acceleration, existing methods reduce fitting cost by partitioning parameters \cite{redman2020kot}, improve robustness with truncated singular value decomposition \cite{tano2020dmd}, or use weight-level fidelity measures for selective extrapolation \cite{wang2026iclr}. However, parameter-only DMD acceleration can be less effective for adaptive optimisers such as Adam. This limitation reflects three practical challenges. First, adaptive optimisers introduce history-dependent dynamics through internal states, so parameters alone do not fully determine the update. Second, stochastic mini-batch gradients \cite{robbins1951stochastic, bottou2010SGD} make training trajectories noisy and Koopman estimation less reliable. As illustrated in Figure~\ref{fig:intro_cifar_alexnet_adam}, on CIFAR-10 with AlexNet and Adam, the parameter-only Koopman baseline \cite{redman2020kot} becomes unstable after prediction is applied, whereas our method reaches the optimiser's best loss and accuracy earlier in wall-clock time. Third, estimating operators from dense parameter histories can incur substantial memory overhead for large models. These challenges motivate an augmented, strided, and safeguarded formulation that models optimiser-dependent training states, mitigates the effects of mini-batch noise, reduces snapshot storage requirements, and adaptively decides when, and for how long, Koopman prediction can be trusted. 
The contribution of the paper can be summarised as follows:

\begin{itemize}
    \item We propose an augmented Koopman dynamics framework for neural network training that lifts the state to include both model parameters and optimiser internal states, enabling a more reliable linear approximation of modern optimisation trajectories. % especially for momentum-based adaptive methods such as Adam and AdamW.  Proposed an augmented Koopman  ... to ...
    \item We introduce a multi-step Koopman embedding scheme together with ridge-regularised DMD to suppress high-frequency stochastic fluctuations from mini-batch training and improve the numerical stability of estimation while reducing snapshot storage requirements. %introduced a scheme to adaptively...(safeguard)
    \item We design a safeguarding mechanism that evaluates Koopman-extrapolated candidates on a safeguard set and adaptively selects the prediction horizon with the lowest safeguard loss, ensuring that the extrapolated iterate does not underperform the backpropagation iterate. %noise filter
    \item We validate the proposed method experimentally across multiple optimisers and architectures, showing substantial reductions in backpropagation steps and wall-clock training time while maintaining, and in some cases improving, final accuracy. %experiments validate...
\end{itemize}

%despite the difficulties, that are nonlinear with hidden states and noisy due to batch updates.
\section{Background} \label{sec:background} % The name of each section need to be considered.

% This section reviews the preliminary concepts needed for our approach. We first introduce the Koopman operator \cite{Mezic2005, Budisicetal2012applied_koopman,brunton2021modernkoopmantheorydynamical}  and its finite-dimensional approximation via Dynamic Mode Decomposition (DMD) \cite{Rowleyetal2009DMD, Williamsetal2015EDMD}. We then describe how neural network training can be interpreted as a discrete-time dynamical system. 
\subsection{Koopman operator theory}

%\textcolor{blue}{KY: only introduce preliminary knowledge of KOT here, without mentioning NN training.}
\label{sec:koopman_background}
Consider a discrete-time dynamical system
\begin{equation}
    x_{t+1} = T(x_t), \qquad x_t \in \mathcal{X},
\end{equation}
where $T:\mathcal{X}\to\mathcal{X}$ is in general a nonlinear mapping. Rather than analysing the state trajectory directly, Koopman operator theory describes the evolution of observables. Let
\begin{equation}
    \mathbf{g}:\mathcal{X}\to\mathbb{R}^d,
    \qquad
    \mathbf{g}(x)
    =
    [g_1(x), g_2(x), \dots, g_d(x)]^\top
\end{equation}
denote a vector-valued observable, where each component $g_i:\mathcal{X}\to\mathbb{R}$ is a scalar observable. 
% \textcolor{red}{XXX is this meant to be complex or just a symbol for the codomain? XXX } \textcolor{blue}{In general it can be complex? but in our settings, it is not complex.}
The Koopman operator $\mathcal{K}$ associated with $T$ is defined by its action on observables:
\begin{equation}
    \mathbf{g}(x_{t+1})= \mathbf{g}(T(x_t))= (\mathcal{K}\mathbf{g}) (x_t).
\end{equation}
Although $T$ may be nonlinear, the Koopman operator is linear on the space of observables \cite{Mezic2005, Budisicetal2012applied_koopman,brunton2021modernkoopmantheorydynamical}.

This property provides a way to represent nonlinear state dynamics through linear evolution of observables. In general, the full Koopman operator acts on an infinite-dimensional function space, thus practical algorithms approximate the Koopman action on a finite-dimensional subspace determined by the chosen observables.
\subsection{Dynamic mode decomposition (DMD)} 
Dynamic Mode Decomposition (DMD) \cite{Rowleyetal2009DMD, Williamsetal2015EDMD} provides a finite-dimensional, data-driven approximation of the Koopman operator using consecutive snapshot pairs. Given snapshot matrices
\begin{equation}
    G = [\mathbf{g}(x_1), \mathbf{g}(x_2), \dots, \mathbf{g}(x_{m-1})],
    \qquad
    G' = [\mathbf{g}(x_2), \mathbf{g}(x_3), \dots, \mathbf{g}(x_m)],
\end{equation}
DMD seeks a linear operator $K$ that best advances the snapshots in the least-squares sense:
\begin{equation}
    K
    =
    \argmin_{K}
    \,
    \|G' - KG\|_F^2 .
\end{equation}
The resulting approximation satisfies
\begin{equation}
    G' \approx K G.
\end{equation} The estimated operator can then be used to propagate the state forward by repeated matrix multiplication, providing a linear surrogate for the underlying nonlinear dynamics.
% background knowledge of koopman operator and DMD (as the augmented dynamics is used)

\subsection{Neural network training as a dynamical system}
\label{sec:nn_training_dynamics}
The training process of a neural network can be viewed as a discrete-time dynamical system over its parameters. Let $\boldsymbol{\theta}_t \in \mathbb{R}^N$ denote the vector of trainable parameters after the $t$-th update, where $N$ is the number of parameters. A training algorithm induces an update map
\begin{equation}
    \boldsymbol{\theta}_{t+1} = \mathcal{T}(\boldsymbol{\theta}_t),
    \label{simple_training_dynamcis}
\end{equation}
where $\mathcal{T}:\mathbb{R}^N \to \mathbb{R}^N$ represents one optimisation step, such as gradient descent. For example, full-batch gradient descent corresponds to
\begin{equation}
    \mathcal{T}(\boldsymbol{\theta})
    =
    \boldsymbol{\theta}
    -
    \eta \nabla_{\boldsymbol{\theta}} \mathcal{L}(\boldsymbol{\theta}),
\end{equation}
where $\eta$ is the learning rate and $\mathcal{L}$ is a differentiable training objective. For stochastic optimisation methods such as SGD, the update map may also depend on the sampled mini-batch and other sources of randomness. Nevertheless, the parameter trajectory can still be studied as a sequence of snapshots generated by the training process.

This dynamical-systems viewpoint has been used in prior work on accelerating neural network training with Koopman operator methods \cite{redman2020kot, wang2026iclr, tano2020dmd}. These methods approximate the nonlinear parameter dynamics in \eqref{simple_training_dynamcis} by learning a finite-dimensional linear surrogate from consecutive parameter snapshots. In particular, prior work uses the identity observable on the parameter space, so that the Koopman operator is approximated directly on the parameter coordinates:
\begin{equation}
    \boldsymbol{\theta}_{t+1}
    \approx
    K\boldsymbol{\theta}_t,
    \label{eq:koopman_linear}
\end{equation}
where $K\in\mathbb{R}^{N\times N}$ is a finite-dimensional approximation of the Koopman operator acting on the parameter coordinates. The operator $K$ can be estimated from a sequence of parameter snapshots using DMD, yielding a linear surrogate for the local evolution of the training trajectory.
\section{Koopman Accelerated Training}\label{sec:method}

Prior Koopman-based acceleration methods typically learn the training dynamics directly in parameter space, using only the trajectory of $\boldsymbol{\theta}_t$. This is limiting for modern optimisers, whose future updates depend not only on parameters but also on internal states such as momentum or adaptive moments. We therefore introduce an optimiser-dependent augmented state in Section~\ref{sec:augmented_koopman}. In addition, mini-batch stochasticity makes consecutive updates noisy and can destabilise one-step Koopman estimates; Section~\ref{sec:multistep_koopman} addresses this by learning a multi-step approximation that captures the trajectory at a coarser temporal scale. Finally, because the appropriate extrapolation horizon is not known in advance, Section~\ref{sec:safeguard} introduces a safeguarding mechanism that evaluates the predicted candidates by safeguard loss and retains the latest optimiser iterate as a fallback.
\subsection{Proposed framework}
\begin{figure}[t]
    \centering
    \includegraphics[width=0.8\linewidth]{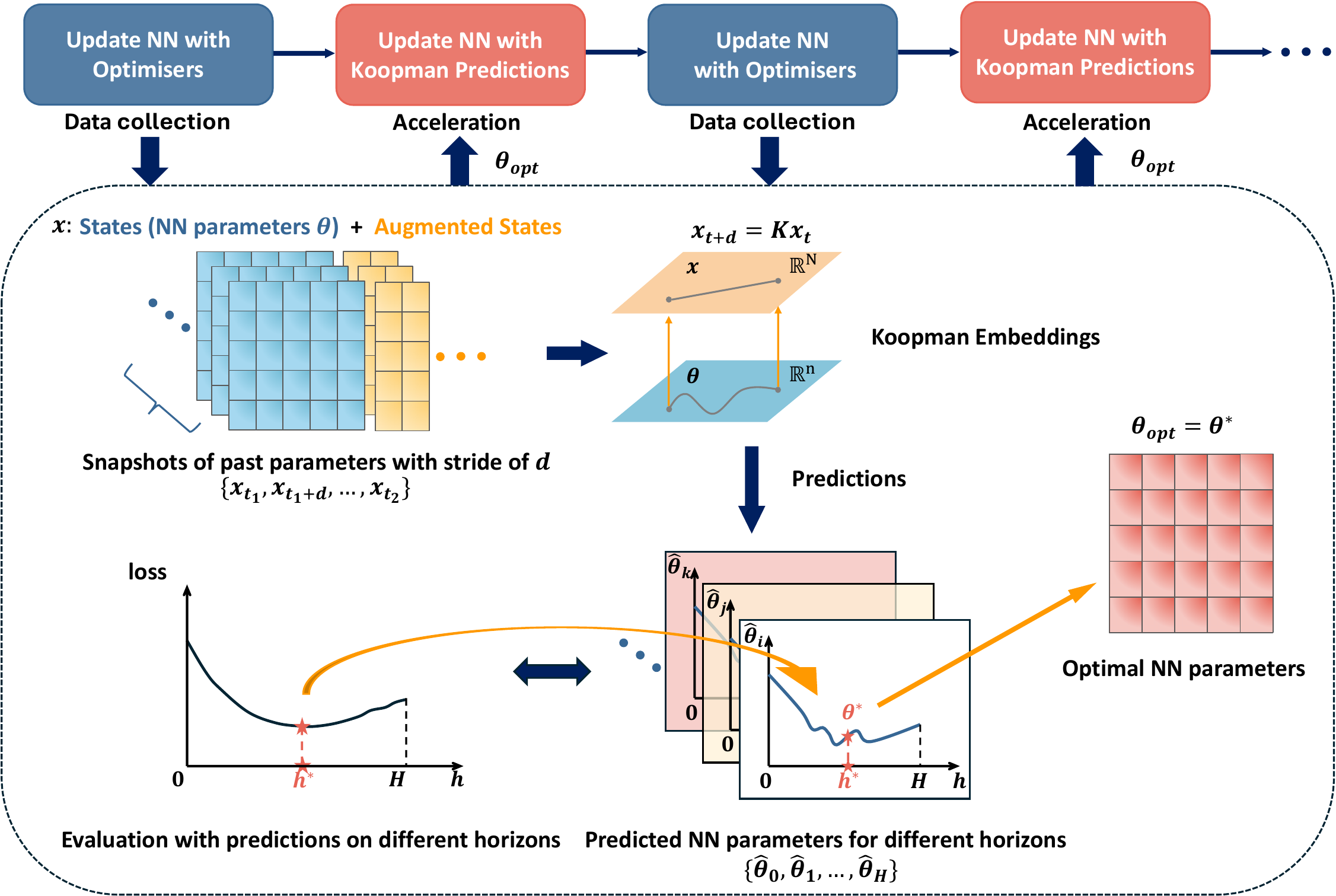}
    \caption{Framework of Accelerating Neural Network Training with Augmented Koopman Dynamics.
    % Overview of the proposed Koopman-accelerated training framework. The method alternates between standard optimiser updates and Koopman-based acceleration. During the data collection phase, strided snapshots of the augmented training state, consisting of network parameters and optimiser-dependent internal states, are collected from recent optimiser updates. A regularized DMD procedure is then used to estimate a multi-step Koopman operator, which extrapolates the augmented state over multiple prediction horizons. The corresponding predicted parameter vectors are evaluated on a safeguard set, and the candidate with the lowest safeguard loss is selected to resume standard optimiser-based training.
    }
    \label{fig:framework}

\end{figure}
\label{sec:proposed_framework}
As Figure~\ref{fig:framework} and Algorithm~\ref{alg: koopman training algorithm} show, the proposed training procedure alternates between standard optimiser updates and Koopman-based acceleration. Each cycle consists of the following steps:
\begin{itemize}
    \item Run the standard optimiser for a fixed number of iterations and collect strided snapshots of the augmented training state
    \(\{x_{t_1}, x_{t_1+d}, x_{t_1+2d}, \ldots, x_{t_2}\}\).
    \item Estimate a linear multi-step Koopman operator \(K_d\) from the collected augmented-state trajectory using regularised DMD.
    \item Extrapolate the augmented state over multiple prediction horizons by generating \(\{\hat{x}_0,\hat{x}_1,\ldots,\hat{x}_H\}\), where
    \(\hat{x}_0=x_{t_2}\) is the most recent augmented state.
    \item Extract the corresponding neural network parameters \(\{\hat{\theta}_0,\hat{\theta}_1,\ldots,\hat{\theta}_H\}\) from the predicted augmented states using the projection \(\hat{\theta}_h=P_\theta \hat{x}_h\).
    \item Select the best candidate parameters
    \(\theta_{\mathrm{opt}}\in\{\hat{\theta}_0,\hat{\theta}_1,\ldots,\hat{\theta}_H\}\)
    using safeguard loss.
    \item Resume standard optimiser updates from \(\theta_{\mathrm{opt}}\) and repeat the
    cycle.
\end{itemize}
This alternating procedure advances the training trajectory through Koopman prediction whenever the learned dynamics are reliable. 
% while falling back to the current optimiser iterate when the predicted candidates do not improve safeguard loss.
It therefore reduces the number of backpropagation updates. We now introduce each component of the method in detail.
\subsection{Augmented Koopman dynamics}\label{sec:augmented_koopman}

A key design choice is the state on which the Koopman operator acts. While existing methods often use parameter snapshots $\boldsymbol{\theta}_t$ alone, this is insufficient for modern optimisers whose future updates depend on internal variables. Thus, $\boldsymbol{\theta}_t$ generally does not form a closed Markovian state. We therefore augment the training state with the internal variables of the optimiser. Let \(\boldsymbol{\theta}_t \in \mathbb{R}^{N}\) denote the vector of trainable network parameters included in the Koopman acceleration process, where \(N\) is the number of such parameters. Let \(\mathbf{s}_t\) denote the optimiser state at the same iteration. We define the augmented state as
\begin{equation}
\mathbf{x}_t =
\begin{bmatrix}
\boldsymbol{\theta}_t \\
\mathbf{s}_t
\end{bmatrix}.
\end{equation}
The optimiser induces an update rule on this augmented state,
\begin{equation}\label{full_dynamics}
\mathbf{x}_{t+1} = \mathcal{T}_t(\mathbf{x}_t),
\end{equation}
where $\mathcal{T}_t$ includes both the parameter update and the update of the optimiser state. The subscript $t$ allows the update rule to account for time-dependent effects, such as mini-batch sampling and learning-rate schedules. 
% \textcolor{red}{XXX Should we use the same sybol with previous mappings, or have it as caligraphic? Previous pappings time-invariant?XXX}
For example, Adam maintains first- and second-moment estimates of the stochastic gradient. In this case, the optimiser state is $\mathbf{s}_t = (\mathbf{m}_t, \mathbf{v}_t)$, and the augmented state becomes
\begin{equation}
\mathbf{x}_t =
\begin{bmatrix}
\boldsymbol{\theta}_t \\
\mathbf{m}_t \\
\mathbf{v}_t
\end{bmatrix}
\in \mathbb{R}^{3N}.
\end{equation}
The next parameter vector $\boldsymbol{\theta}_{t+1}$ depends not only on $\boldsymbol{\theta}_t$, but also on the moment estimates $\mathbf{m}_t$ and $\mathbf{v}_t$, which summarise information from previous gradients. Therefore, the augmented state provides a more complete description of the optimiser dynamics. 

We can approximate the nonlinear evolution of the augmented state by a Koopman operator,
\begin{equation}\label{full_KOT}
\mathbf{x}_{t+1} \approx K \mathbf{x}_t,
\end{equation}
where $K$ is learned from snapshots of the augmented training trajectory. The predicted network parameters are recovered by projecting the augmented state onto its parameter block,
\begin{equation}
{\boldsymbol{\theta}}_{t+1} \approx P_{\theta} K \mathbf{x}_t,
\end{equation}
where $P_{\theta}$ denotes the projection onto the parameter component of the augmented state. This augmented formulation yields a learned dynamical model that more accurately approximates the state evolution induced by the optimiser. It also gives a unified way to handle different optimisers: only the definition of $s_t$ changes, while the Koopman estimation procedure remains the same.

\subsection{Multi-step Koopman Embeddings}\label{sec:multistep_koopman}

Mini-batch training introduces substantial noise into the optimisation trajectory. Since each update is computed from a different mini-batch, consecutive parameter changes may contain high-frequency fluctuations that are not representative of the longer-term training dynamics. Fitting a one-step Koopman operator to such transitions can make the estimate sensitive to stochastic variation and can lead to unstable extrapolation.

To mitigate this effect, we estimate a Koopman operator from state pairs sampled with stride \(d\). Specifically, rather than approximating the one-step transition $x_t \mapsto x_{t+1}$, we approximate the d-step transition $x_t \mapsto x_{t+d}$ as
\begin{equation}
\mathbf{x}_{t+d} \approx K_d \mathbf{x}_t, 
\end{equation}
where \(K_d\) denotes the Koopman operator associated with a \(d\)-step transition.

For a deterministic, time-homogeneous update rule $\mathcal{T}$, the $d$-step transition is
\begin{equation}
\mathbf{x}_{t+d} = \mathcal{T}^{d}(\mathbf{x}_t),
\end{equation}
where $\mathcal{T}^{d}$ is the $d$-fold composition of $\mathcal{T}$. During stochastic training, however, the update map generally varies across iterations because of mini-batch sampling. The $d$-step transition is therefore more accurately expressed as
\begin{equation}
\mathbf{x}_{t+d}
=
\mathcal{T}_{t+d-1}
\circ
\mathcal{T}_{t+d-2}
\circ
\cdots
\circ
\mathcal{T}_{t}(\mathbf{x}_t).
\end{equation}
Thus, the learned operator $K_d$ captures the net effect of $d$ optimiser steps rather than that of a single noisy update. This coarser temporal resolution reduces sensitivity to fluctuations associated with individual mini-batches while preserving the overall training trajectory.
\newline
To estimate $K_d$, we collect augmented-state snapshots over an iteration window $[t_1,t_2]$, with successive snapshots separated by $d$ optimiser steps. Assuming that $t_2=t_1+Md$ for some integer $M$, the collected snapshots are
\begin{equation}
\mathbf{x}_{t_1},\,
\mathbf{x}_{t_1+d},\,
\mathbf{x}_{t_1+2d},\,
\ldots,\,
\mathbf{x}_{t_2}.
\end{equation}
We arrange consecutive snapshot pairs into the data matrices
\begin{equation}
G =
\begin{bmatrix}
\mathbf{x}_{t_1} & \mathbf{x}_{t_1+d} & \cdots & \mathbf{x}_{t_2-d}
\end{bmatrix},
\qquad
G' =
\begin{bmatrix}
\mathbf{x}_{t_1+d} & \mathbf{x}_{t_1+2d} & \cdots & \mathbf{x}_{t_2}
\end{bmatrix}.
\end{equation}
The $d$-step Koopman operator is then estimated by solving the regularised DMD problem
\begin{equation}\label{regularized_dmd}
K_d
=
\argmin_{K_d}
\left\|G' - K_d G\right\|_{F}^{2}
+
\lambda \left\|K_d\right\|_{F}^{2}.
\end{equation}
% This is with a slight abuse of notation assuming the minimizer is unique.
where $\lambda \geq 0$ is the regularisation parameter. The ridge penalty \cite{hastie2009elements,hoerl1970ridge} improves the conditioning of the estimation problem and reduces its sensitivity to noisy or nearly linearly dependent snapshots. 
% A closed-form solution is
% \begin{equation}
% K =
% F'F^{\top}
% \left(FF^{\top} + \lambda I\right)^{-1}.
% \end{equation}
% For large augmented states, the same computation can be implemented using a low-rank or snapshot-space form.
The use of strided snapshots also reduces the storage cost of operator estimation. In particular, retaining only every $d$-th augmented state reduces the number of stored snapshots by a factor of $d$, allowing the data-collection window to cover a longer portion of the training trajectory under a fixed memory budget. 
% To learn a useful local approximation of the training dynamics, the collection window should span a sufficiently long part of the trajectory.
\begin{algorithm}[t]
\caption{Koopman-Accelerated Training} 
\label{alg: koopman training algorithm}
\begin{algorithmic}[1]
\Require Network $f$ parameterised by $\boldsymbol{\theta}$, initial augmented state $\mathbf{x}_0$, total iterations $t_{\mathrm{total}}$, warm-up iterations $t_s$, data collection window $[t_1, t_2]$, stride $d$, maximum prediction steps $H$, optimiser $\mathcal{T}_t(\cdot)$
\Ensure Trained parameters $\boldsymbol{\theta}^*$
\State \textbf{Initialise:} $t \leftarrow 0$, $i \leftarrow 0$,  empty buffer $\mathbf{X}$ 
\While{$t < t_{\mathrm{total}}$}
\If{$i < t_s$} \Comment{Warm-up phase (no Koopman)}
    \State $\mathbf{x}_{t+1} \leftarrow \mathcal{T}_t(\mathbf{x}_t)$ 
    \State $t \leftarrow t+1, \;i \leftarrow i+1$
\Else \Comment{Start Koopman acceleration}
    \If{$i \leq t_2$} \Comment{Data collection phase}
    \State $\mathbf{x}_{t+1} \leftarrow \mathcal{T}_t(\mathbf{x}_t)$
    \State $t \leftarrow t+1, \;i \leftarrow i+1$
    \If{$i \geq t_1$}
    % \If{$i \bmod d = 0$}
    \State Append $\mathbf{x}_t$ to buffer $\mathbf{X}$ with stride $d$ 
    \EndIf
    % \State $i \leftarrow i+1$, $t \leftarrow t+1$
    \Else \Comment{Koopman prediction phase}
    \State Construct data matrices $G \gets \mathbf{X}[:,\!:\!-1]$ and $G' \gets \mathbf{X}[:,1\!:]$
    % \State Construct data matrix $F = [\mathbf{x}_{t_s+n\times L}\quad \mathbf{x}_{t_s+n\times L+d}\;...\; \mathbf{x}_{t_s+n\times L+d \times \lfloor \frac{L-d}{d}\rfloor}]$
    % \State Construct shifted data matrix $F' = [\mathbf{x}_{t_s+n\times L+d}\quad \mathbf{x}_{t_s+n\times L+2 \times d}\;...\; \mathbf{x}_{t_s+n\times L+d \times \lfloor \frac{L}{d}\rfloor}]$ 
    % \State Compute Koopman operator $\mathbf{K} = F'F^+$, where $F^+ = (F^\dagger F)^{-1} F^\dagger$ 
    % \State $\hat{\mathbf{x}}_{0} \gets \mathbf{x}_t$
    \State Compute Koopman operator $K_{{d}}$ via \eqref{regularized_dmd}
    \State Initialise $\hat{\mathbf{x}}_{0} \gets \mathbf{x}_{t}$
    \For{$h=0$ to $H-1$} 
    \State $\hat{\mathbf{x}}_{h+1} \gets K_d\hat{\mathbf{x}}_h$
    % \State Extract $\hat{\boldsymbol{\theta}}_h$ from $\hat{\mathbf{x}}_h$
    \EndFor
    \State Select $\boldsymbol{\theta}_{\mathrm{opt}}$ from $\{\hat{\boldsymbol{\theta}}_0,..., \hat{\boldsymbol{\theta}}_H$\} via \eqref{optimal_w_selection} 
    \State Update $\boldsymbol{\theta}_t \leftarrow \boldsymbol{\theta}_{\mathrm{opt}}$
    % \State \label{reset hidden state} Optionally update $ \mathbf{x}_t$ accordingly 
    \State Reset $i \leftarrow 0$, clear $\mathbf{X}$
    \EndIf
\EndIf
\EndWhile
\State \Return $\boldsymbol{\theta}^* = \boldsymbol{\theta}_t$
\end{algorithmic}
\end{algorithm}
\subsection{Safeguarding Mechanism for Predictions}\label{sec:safeguard}
After estimating the $d$-step Koopman operator, we use it to generate candidate training states. Let $\hat{\mathbf{x}}_h$ denote the augmented state predicted at horizon $h$, and let $\hat{\boldsymbol{\theta}}_h$ denote its parameter component. Initialising the prediction sequence with the most recent augmented state obtained through standard optimiser updates, we set
\begin{equation}
\hat{\mathbf{x}}_0 = \mathbf{x}_{t_2}.
\end{equation}
We then generate a sequence of candidate states by repeatedly applying the linear operator:
\begin{equation}
\hat{\mathbf{x}}_{h+1} = K_d \hat{\mathbf{x}}_h,
\qquad h = 0,\ldots,H-1,
\end{equation}
where $H$ is the maximum prediction horizon. The corresponding parameter vector is extracted using
\begin{equation}
\hat{\boldsymbol{\theta}}_h = P_{\theta}\hat{\mathbf{x}}_h,
\qquad h = 0,\ldots,H.
\end{equation}
The predicted states correspond to different extrapolation horizons, and the performance of these candidates cannot be determined a priori. We therefore evaluate the predicted candidates on a safeguard set and select the candidate that minimises the safeguard loss. Specifically, we select the best candidate according to 
\begin{equation}\label{optimal_w_selection}
\boldsymbol{\theta}_{\mathrm{opt}}
=
\argmin_{\boldsymbol{\theta} \in \{\hat{\boldsymbol{\theta}}_0,\hat{\boldsymbol{\theta}}_1,\ldots,\hat{\boldsymbol{\theta}}_H\}}
\mathcal{L}_{\mathrm{safe}}(\boldsymbol{\theta}).
\end{equation}
The safeguard loss $\mathcal{L}_{\mathrm{safe}}$ is evaluated on a subset sampled from the training set, see Appendix \ref{app:safeguard_loss} for its formal definition. These samples remain part of the ordinary training data and may therefore also be used in subsequent optimiser updates. If multiple candidates attain the same minimum safeguard loss, we select the candidate associated with the smallest prediction horizon.
\newline
Including the zero-horizon candidate 
$\hat{\boldsymbol{\theta}}_0 = \boldsymbol{\theta}_{t_2}$,
provides a natural fallback and ensures that
\begin{equation}
\mathcal{L}_{\mathrm{safe}}
\left(\boldsymbol{\theta}_{\mathrm{opt}}\right)
\leq
\mathcal{L}_{\mathrm{safe}}
\left(\boldsymbol{\theta}_{t_2}\right).
\end{equation}
Consequently, if none of the Koopman-predicted candidates improves upon the current iterate according to the safeguard loss, the method keeps the current parameters and continues with standard optimiser updates. The safeguard therefore prevents the acceleration step from accepting an extrapolation that degrades performance relative to the most recent backpropagation iterate, as measured on the safeguard set.
% The validation set is used only for candidate selection and not for gradient computation. In practice, it can be a held-out safeguard split or a small fixed subset of the training data used to compare the candidate horizons.

After selecting $\boldsymbol{\theta}_{\mathrm{opt}}$, training resumes from $\boldsymbol{\theta}_{\mathrm{opt}}$ using standard optimiser updates. The procedure then continues to alternate between standard optimiser updates and Koopman-based prediction. Algorithm~\ref{alg: koopman training algorithm} summarises the proposed training procedure. Here, $t$ denotes the global training iteration counter of optimiser, while $i$ denotes the local iteration counter within each data collection phase. 

For simplicity of presentation, Algorithm~\ref{alg: koopman training algorithm} assumes that all trainable network parameters are included in the Koopman acceleration process. This is not a requirement of the proposed method. In practice, Koopman acceleration may be applied to only a selected subset of the parameters, while the remaining parameters are held fixed during the Koopman prediction phase. Standard optimiser updates for all trainable parameters resume after this phase. The theoretical time and space complexity analysis is provided in Appendix \ref{computational_complexity_analysis}. The convergence analysis is provided in Appendix \ref{A: convergence analysis}.

% Include some stability proof, after using the safeguarding mechanism

% Present the full algorithms of sequential DMD -- The data collection process t_1 can start from any training stages

% Draw a flowchart to explain the logic of work

% \subsection{Memory and computation analysis}\label{sec:memory}
% How the memory and computation cost of Koopman operator compared with the memory and computation cost of backpropagation

% \subsection{Ridge regression}
% The detailed implementation of ridge regression, once the data is stored in batched form, i.e, swap the direction of state dim with time, it will become the exact same form as ridge regression.
% \subsection{Intuition behind the algorithm}
% Can be considered as a LPF that taking an average effect and reuse some past iterates
\section{Experiments}
\label{Main experiments}
We evaluate the proposed Koopman-accelerated training method across different image classification tasks, neural network architectures, and optimisers. The experiments are designed to answer three questions. First, can the proposed method reduce the wall-clock time required to reach the performance attained by standard optimiser training? Second, does the proposed method remain reliable across different optimiser dynamics, including adaptive optimisers whose updates depend on internal states? Third, does the augmented Koopman formulation provide more consistent acceleration and better training progress than a parameter-only Koopman baseline?

We compare three training procedures. The first is the original optimiser, which performs standard backpropagation updates throughout training. The second is a parameter-only Koopman baseline, following prior Koopman-based acceleration methods that fit a linear predictor directly to the network parameter trajectory. The third is our proposed augmented Koopman method. For all methods, we measure end-to-end wall-clock time. In particular, the runtime reported for our method includes snapshot collection, Koopman operator estimation, and safeguard-based selection.
\paragraph{Evaluation metrics.}
We report time-to-best-loss (TTB-Loss), time-to-best-accuracy (TTB-Acc), and runtime reduction. TTB-Loss is the wall-clock time required for a method to reach the best training loss achieved by the corresponding standard optimiser within the training budget. TTB-Acc is defined analogously as the time required to reach the best test accuracy achieved by the standard optimiser. The runtime reduction is computed relative to the standard optimiser as
\[
    \mathrm{Reduction} =
    \frac{T_{\mathrm{optimiser}} - T_{\mathrm{ours}}}{T_{\mathrm{optimiser}}} \times 100\%,
\]
where \(T_{\mathrm{optimiser}}\) denotes the time required by the original optimiser and \(T_{\mathrm{ours}}\) denotes the time required by the accelerated method. We also report training loss and test accuracy at the same optimiser step, which evaluates whether the accelerated procedure reaches better models with the same number of standard gradient-based updates.
\paragraph{Tasks, models, and optimisers.}
We evaluate our method on image classification benchmarks of varying scales, including MNIST \cite{lecun1998gradient}, CIFAR-10 \cite{krizhevsky2009cifar}, and ImageNet-1K \cite{russakovsky2015imagenet}. The evaluated architectures include fully connected network (FCN), FCN-dropout, fully convolutional network (ConvNet), AlexNet \cite{NIPS2012_alexnet}, and ResNet-50 \cite{He_2016_CVPR_RESNET, torchvision2016}. We test several commonly used optimisers, including SGD, AdaDelta, Adam, and AdamW. This combination allows us to evaluate both relatively simple optimiser dynamics and adaptive optimisers with history-dependent updates. The source code can be found at \href{https://github.com/kathiehjy/Augmented-Koopman-Training}{Accelerating-NN-Training-with-Augmented-Koopman}.
\subsection{Results}
\begin{table}[t]
\centering
\caption{Runtime comparison across different tasks and datasets.}
\label{tab:runtime-comparison}
\small
\setlength{\tabcolsep}{4pt}
\resizebox{1.\textwidth}{!}{
\begin{tabular}{lllcccccccc}
\toprule
\multirow{2}{*}{Dataset} 
& \multirow{2}{*}{Model} 
& \multirow{2}{*}{Optimiser}
& \multicolumn{3}{c}{TTB-Loss (s)}
& \multicolumn{3}{c}{TTB-Acc (s)}
& \multicolumn{2}{c}{Runtime Reduction (\%)} \\
\cmidrule(lr){4-6} \cmidrule(lr){7-9} \cmidrule(lr){10-11}
& & 
& Optimiser & Baseline & Ours
& Optimiser & Baseline & Ours
& Train Loss & Test Acc. \\
\midrule

\multirow{2}{*}{MNIST}
 & FCN   & AdamW    & 155.075 & not reached & \textbf{117.647} & 95.819 & not reached & \textbf{84.860} & \textbf{24.1} & \textbf{11.4} \\
 %& SGD   & 39.479 & 22.691 &  \textbf{20.858 } &  36.998  &23.809& \textbf{22.164}    & \textbf{47.2} & \textbf{40.1} \\
& FCN-dropout & Adam     & 129.986 & not reached & \textbf{92.099} & 133.077  & not reached &  \textbf{58.012} & \textbf{29.1} & \textbf{56.4} \\
% & Adam   & 49.385   & not reached    & \textbf{38.535}   & 46.690        & not reached       & \textbf{37.907}      & \textbf{22.0}   & \textbf{18.8}         \\
\cmidrule(lr){1-11}

\multirow{2}{*}{CIFAR10}
& ConvNet  & AdamW   & 314.267 & 266.081  & \textbf{192.764}  & 315.698 & 257.989 &  \textbf{233.103} & \textbf{38.6} & \textbf{32.9}  \\
& AlexNet & Adam & 129.917  & not reached & \textbf{89.892} & 129.917 & not reached &  \textbf{96.944} & \textbf{30.8}& \textbf{25.4} \\
\bottomrule
\end{tabular}}
\end{table}

\begin{table}[t]
\centering
\caption{Runtime comparison on MNIST.}
\label{tab:runtime-comparison-mnist}
\small
\setlength{\tabcolsep}{4pt}
\resizebox{1.\textwidth}{!}{
\begin{tabular}{llcccccccc}
\toprule
\multirow{2}{*}{Model} 
& \multirow{2}{*}{Optimiser}
& \multicolumn{3}{c}{TTB-Loss (s)}
& \multicolumn{3}{c}{TTB-Acc (s)}
& \multicolumn{2}{c}{Runtime Reduction (\%)} \\
\cmidrule(lr){3-5} \cmidrule(lr){6-8} \cmidrule(lr){9-10}
& 
& Optimiser & Baseline & Ours
& Optimiser & Baseline & Ours
& Train Loss & Test Acc. \\
\midrule

\multirow{4}{*}{FCN}
& SGD      & 156.845 & 141.900 &  \textbf{132.279}  & 149.692  &not reached & not reached$^\dagger$  & \textbf{15.7} & $\_^{\dagger}$  \\
% & AdaDelta & 38.803 & not reached & \textbf{28.120} & 24.859 & not reached & \textbf{21.313} & \textbf{27.5} &\textbf{14.3}  \\
& Adam     & 174.193 & not reached & not reached$^*$ &144.593  & not reached &  \textbf{119.756}  & $\_^*$ & \textbf{17.2} \\
& AdamW    & 159.094 & not reached & \textbf{117.772} & 95.819 & not reached & \textbf{84.860} & \textbf{11.4} & \textbf{26.0} \\
\cmidrule(lr){1-10}

\multirow{4}{*}{FCN-dropout}
% & SGD      &  &  &  &  a  &c& \textbf{22.164}    &  & \textbf{40.1}  \\
& AdaDelta & 162.068 & 66.352  & \textbf{63.615} & 97.472 & 47.881 & \textbf{45.268} & \textbf{60.7} & \textbf{53.6} \\
& Adam     & 129.986 & not reached & \textbf{92.099} & 133.077  & not reached &  \textbf{58.012} & \textbf{29.1} & \textbf{56.4} \\
& AdamW   & 151.276 & not reached & \textbf{118.454} & 148.394 & not reached & \textbf{90.599} & \textbf{21.7} & \textbf{38.9} \\
\bottomrule
\end{tabular}}

\begin{flushleft}
\footnotesize
Further discussion of the FCN results with SGD and Adam is provided in Section~\ref{para:runtime acceleration}.
% For FCN with SGD, the optimiser attains its best test accuracy of 98.23\% at 149.692\,s. Our method attains 98.22\% at 129.594\,s, closely matching the optimiser's best accuracy in less wall-clock time in this run, while the parameter-only baseline attains its best accuracy of 98.167\% at 175.168\,s. Neither method reaches the optimiser's target accuracy, we therefore report their TTB-Acc as ``not reached'' and do not compute accuracy-based runtime reductions for this setting. For FCN with Adam, our method does not reach the optimiser's minimum training loss within the training budget, but reaches its best test accuracy in 119.756s, compared with 144.593s for the optimiser, yielding a 17.2\% runtime reduction. Our method subsequently exceeds the optimiser's best test accuracy,  illustrating that faster attainment of the target test accuracy does not necessarily imply faster attainment of the target training loss. Detailed training curves for these model and tasks in Table 1 and 2 are shown in Appendix \ref{app:results}.
% \(\dagger\) Not applicable for TTB-Acc reduction. The standard optimiser reaches its best validation accuracy early, but this best accuracy is substantially lower than the final accuracy achieved by our method. Thus, the optimiser-defined TTB-Acc target is too weak in this setting and does not provide a meaningful acceleration comparison, as shown in Figure \ref{fig:mnist_dropout_adam_new}.
\end{flushleft}

\end{table}

\begin{figure}[h]
    \centering

    \begin{subfigure}{0.24\textwidth}
        \centering
        \includegraphics[width=\linewidth]{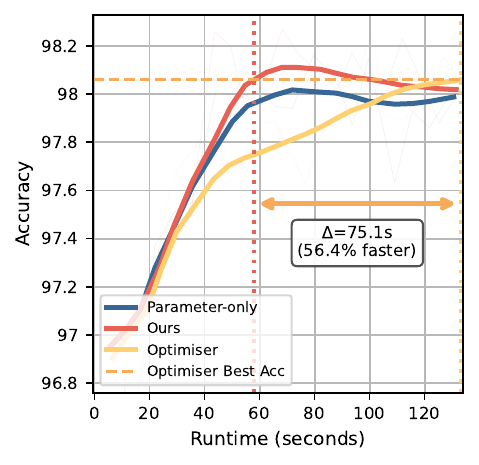}
    \end{subfigure}
    \hfill
    \begin{subfigure}{0.24\textwidth}
        \centering
        \includegraphics[width=\linewidth]{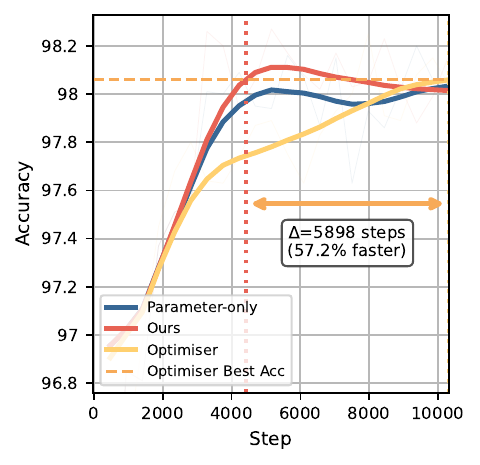}
    \end{subfigure}
    \hfill
    \begin{subfigure}{0.24\textwidth}
        \centering
        \includegraphics[width=\linewidth]{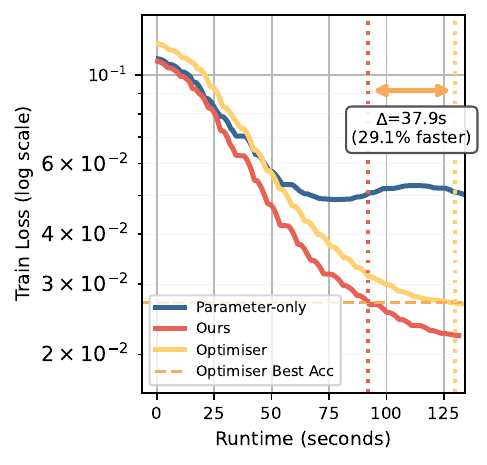}
    \end{subfigure}
    \hfill
    \begin{subfigure}{0.24\textwidth}
        \centering
        \includegraphics[width=\linewidth]{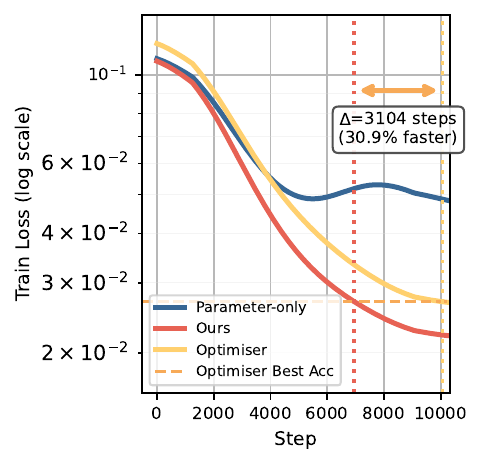}
    \end{subfigure}
    \caption{Result of using FCN-dropout model with Adam for MNIST dataset.}

    \label{fig:mnist_dropout_adam_new}
\end{figure}

\paragraph{Runtime acceleration discussion.} \label{para:runtime acceleration}
Table~\ref{tab:runtime-comparison} reports the runtime comparison across datasets, architectures, and optimisers, with detailed MNIST results in Table~\ref{tab:runtime-comparison-mnist}. In most evaluated settings, our method reduces the wall-clock time required to reach the original optimiser's best training loss and test accuracy. The reported runtime includes all Koopman-related overhead, demonstrating practical computational savings beyond a reduction in the number of gradient-based updates.\\
The MNIST results also highlight differences between the training-loss and test-accuracy criteria. For FCN with SGD, our method achieves a best test accuracy of 98.22\% at 129.594s, closely matching the optimiser's 98.23\% at 149.692s in this run, although the strict accuracy target is not reached. For FCN with Adam, our method does not reach the optimiser's minimum training loss within the training budget, yet reaches the optimiser's best test accuracy 17.2\% sooner and subsequently exceeds it. We report unmet targets as ``not reached'' and omit the corresponding runtime reductions. These results show that acceleration in reaching the target test accuracy need not coincide with acceleration in reaching the target training loss. Detailed training curves are provided in Appendix~C. For the CIFAR-10 experiments with AlexNet in Table~\ref{tab:runtime-comparison}, test accuracy is evaluated after training, and the reported runtime excludes this evaluation overhead. In the other experiments, test accuracy is evaluated at the end of each epoch, with evaluation time included in the reported runtime. Consequently, absolute runtimes across these settings are not directly comparable.\\
Our method replaces portions of the gradient-based trajectory with Koopman predictions and then resumes training with the same underlying optimiser. It therefore serves as an acceleration layer on top of standard optimisation  rather than replacing the optimiser itself.

\paragraph{Comparison with the Koopman baseline.}
The parameter-only Koopman baseline is generally less reliable than the proposed method, especially when acceleration is applied repeatedly during training. A key limitation is that the baseline does not have an explicit mechanism for deciding when to use Koopman prediction and how many prediction steps to accept, leaving the prediction horizon fixed or heuristically chosen. This becomes problematic because long Koopman rollouts are often unreliable: as the number of  predicted steps increases, the extrapolated parameters can move away from the useful training trajectory and degrade loss or accuracy, whereas conservative, short-horizon predictions limit the achievable acceleration.\\
This limitation is particularly relevant for adaptive optimisers such as Adam, AdamW, and AdaDelta, where parameter-only prediction does not fully represent the optimiser state. By contrast, our method evaluates candidates over multiple prediction horizons and includes the current optimiser iterate as a fallback, allowing Koopman prediction to be used more aggressively while avoiding accepted updates that degrade performance. Table~\ref{tab:runtime-comparison} and the detailed MNIST results in Table~\ref{tab:runtime-comparison-mnist} show that this leads to more stable and effective runtime reduction across optimiser types and model architectures. The ablation study in Appendix~\ref{A:ablation} further examines this comparison by progressively adding individual components of the proposed framework to the Koopman baseline, showing their incremental contributions to acceleration performance.
\paragraph{Scalability to ImageNet-1K.} To evaluate the method beyond the smaller models used above, we apply it to ResNet-50 \cite{He_2016_CVPR_RESNET} on ImageNet-1K using SGD with momentum. In this experiment, Koopman acceleration is applied to a subset of parameters rather than to the full network state. As shown in Table \ref{tab:ResNet runtime} and \ref{tab:ResNet_overhead}, the proposed method achieves substantial time-to-target reductions relative to the original optimiser, demonstrating the practical applicability of selective Koopman acceleration to a larger neural architecture. This experiment does not eliminate the underlying state-dimension scalability trade-off, but provides a practical approach for managing it through subset of parameter or layer-wise acceleration.
\begin{table}[h]
\centering
\caption{ResNet50 using SGD with momentum.}
\label{tab:ResNet runtime}
\small
\setlength{\tabcolsep}{4pt}
\resizebox{1.\textwidth}{!}{
\begin{tabular}[h]{llccccccccccc}
\toprule
\multirow{2}{*}{Dataset} 
& \multirow{2}{*}{Model} 
& \multirow{2}{*}{Model parameters} & \multirow{2}{*}{Optimizer}
& \multicolumn{2}{c}{TTB-Loss (s)}
& \multicolumn{2}{c}{TTB-Acc (s)} & \multicolumn{2}{c}{TTB-Top-5 (s)}
& \multicolumn{3}{c}{Runtime Reduction (\%)} \\
\cmidrule(lr){5-6} \cmidrule(lr){7-8} \cmidrule(lr){9-10}
\cmidrule(lr){11-13}
& & &
& Optimiser & Ours
& Optimiser & Ours
& Optimiser & Ours
& Loss & Val. Acc & Val. Top-5\\
\midrule

ImageNet-1K
& ResNet-50  & $\sim$ 25.6M & SGD & 64250 &   \textbf{41199} & 62290 & \textbf{41425} & 62290 &   \textbf{41425} & \textbf{35.88} & \textbf{33.50} & \textbf{33.50} \\
% & ViT-B/16 & $\sim$ 86.6M & AdamW & - & \textbf{-}   & - & \textbf{-}      & \textbf{-}   & \textbf{-} \\
\bottomrule
\end{tabular}}
\end{table}
\begin{table}[h]
\centering
\caption{Memory and computational usage of the Koopman acceleration procedure, including operator fitting, rollout, and candidate evaluation.}
\label{tab:ResNet_overhead}
\small
\setlength{\tabcolsep}{4pt}
\resizebox{1.\textwidth}{!}{
\begin{tabular}{llccccccccccccc}
\toprule
\multirow{2}{*}{Dataset} 
& \multirow{2}{*}{Model}
& \multicolumn{3}{c}{Net Peak GPU memory/MB} & \multicolumn{3}{c}{Peak GPU memory in Koopman stage/MB} & \multirow{2}{*}{CPU overhead/GB} & \multicolumn{4}{c}{Process time per acceleration process/s} \\
\cmidrule(lr){3-5} 
\cmidrule(lr){6-8}
\cmidrule(lr){10-13} 
& 
& Optimiser & Ours & Overhead & Fitting & Rollout & Safeguard & & Fitting & Rollout & Safeguard & Total\\
\midrule

ImageNet-1K
& ResNet-50 & 5755.23 & 5770.23 & 15 & 1372.06 & 2643.5 & 4424.33 & 2.298 & 2.83 & 0.12  & 59.24 & 62.19 \\
 % & ViT-B/16 & - & - & - & \textbf{-}  & - & \textbf{-} & \textbf{-}  & \textbf{-} \\
\bottomrule
\end{tabular}}
\end{table}
\paragraph{Training progress at equal steps.}
% Table~\ref{tab:accuracy-comparison-mnist} compares the methods at the same optimiser step. This comparison focuses on the quality of the training trajectory rather than wall-clock time. 
At the same number of standard optimiser updates, our method often achieves lower training loss and higher test accuracy, suggesting that accepted Koopman predictions move the model to a more advanced point of the training process before standard optimiser updates resume.

Figure~\ref{fig:mnist_dropout_adadelta} provides a visual comparison of the training dynamics. When plotted against wall-clock time, our method reaches low loss and high accuracy earlier than the original optimiser. When plotted against optimiser steps, it also shows faster progress in both loss reduction and accuracy improvement. The baseline curves are less stable in adaptive-optimiser settings, matching the quantitative comparison in the tables. Additional results for MNIST and CIFAR-10 are provided in Appendix~\ref{app:results}, and component-wise ablations are reported in Appendix~\ref{A:ablation}. Appendix~\ref{App: multi-seed and overhead} provides results across multiple random seeds, together with a breakdown of computation time for Koopman fitting, rollout, and safeguard evaluation, and the associated CPU and GPU memory overhead. 

Overall, the experiments answer the three questions affirmatively: the proposed augmented Koopman method reduces end-to-end training time, remains effective across different optimiser dynamics, and provides more consistent acceleration than the parameter-only Koopman baseline.
% \textcolor{blue}{KY: We evaluate our methods cross a variety of popular neural network architectures with different scale for different tasks, including FCN, AlexNet, ... for MNSIT, CIFAR-10,... using a range of optimisers, including SGD \cite{bottou2010SGD}, SGD with momentum \cite{SGD_M}, AdaDelta \cite{Adadelta2012}, Adam \cite{Adam2015iclr}, AdamW \cite{AdamW}.} 

% \subsection{Practical implementation}
% \textcolor{blue}{KY: put this in Appendix!}
% Explain the choice of rcond (svd trunction in the pesudoinverse)
% Also, the proposed algorithm can easily combined with partition method

\section{Conclusions}

We introduced an augmented Koopman framework for accelerating neural network training. The framework models optimiser-dependent training states, learns multi-step Koopman dynamics, and employs a safeguard mechanism to select among candidate prediction horizons. Experiments across a range of datasets, architectures, and optimisers demonstrate that the proposed method can reduce end-to-end training time while maintaining, and even improving, standard optimiser performance.
Despite these promising results, several practical limitations remain. First, scaling the framework to very large models will require more structured or low-rank methods for Koopman operator estimation. This computational burden can be partially alleviated by partitioning the parameter space or applying Koopman acceleration to only a selected subset of parameters. Second, the current framework relies on heuristics about the optimiser dynamics to determine when Koopman acceleration should be invoked. Developing an adaptive criterion that automatically determines when to estimate and apply the Koopman operator is therefore an important direction for future work.

\section*{Acknowledgements and Disclosures}
This research received no specific grant from any funding agency
in the public, commercial, or not-for-profit sectors.
The authors declare no competing interests.
\bibliographystyle{plainnat}
\bibliography{mybib}

\begin{thebibliography}{36}
\providecommand{\natexlab}[1]{#1}
\providecommand{\url}[1]{\texttt{#1}}
\expandafter\ifx\csname urlstyle\endcsname\relax
  \providecommand{\doi}[1]{doi: #1}\else
  \providecommand{\doi}{doi: \begingroup \urlstyle{rm}\Url}\fi

\bibitem[Bottou(2010)]{bottou2010SGD}
L{\'e}on Bottou.
\newblock Large-scale machine learning with stochastic gradient descent.
\newblock In \emph{Proceedings of COMPSTAT}, pages 177--186, 2010.

\bibitem[Brunton et~al.(2022)Brunton, Budi{\v{s}}i{\'c}, Kaiser, and Kutz]{brunton2021modernkoopmantheorydynamical}
Steven~L. Brunton, Marko Budi{\v{s}}i{\'c}, Eurika Kaiser, and J.~Nathan Kutz.
\newblock Modern {Koopman} theory for dynamical systems.
\newblock \emph{SIAM Review}, 64\penalty0 (2):\penalty0 229--340, 2022.

\bibitem[Budi{\v{s}}i{\'c} et~al.(2012)Budi{\v{s}}i{\'c}, Mohr, and Mezi{\'c}]{Budisicetal2012applied_koopman}
Marko Budi{\v{s}}i{\'c}, Ryan Mohr, and Igor Mezi{\'c}.
\newblock Applied {Koopmanism}.
\newblock \emph{Chaos: An Interdisciplinary Journal of Nonlinear Science}, 22\penalty0 (4):\penalty0 047510, 2012.

\bibitem[Dogra and Redman(2020)]{redman2020kot}
Akshunna~S. Dogra and William~T. Redman.
\newblock Optimizing neural networks via {Koopman} operator theory.
\newblock In \emph{Advances Neural Information Processing Systems}, volume~33, 2020.

\bibitem[Duchi et~al.(2011)Duchi, Hazan, and Singer]{duchi2011Adagrad}
John Duchi, Elad Hazan, and Yoram Singer.
\newblock Adaptive subgradient methods for online learning and stochastic optimization.
\newblock \emph{Journal of Machine Learning Research}, 12\penalty0 (61):\penalty0 2121--2159, 2011.

\bibitem[Hastie et~al.(2009)Hastie, Tibshirani, and Friedman]{hastie2009elements}
Trevor Hastie, Robert Tibshirani, and Jerome Friedman.
\newblock \emph{The Elements of Statistical Learning: Data Mining, Inference, and Prediction}.
\newblock Springer, 2 edition, 2009.

\bibitem[He et~al.(2016)He, Zhang, Ren, and Sun]{He_2016_CVPR_RESNET}
Kaiming He, Xiangyu Zhang, Shaoqing Ren, and Jian Sun.
\newblock Deep residual learning for image recognition.
\newblock In \emph{Proceedings of the IEEE Conference on Computer Vision and Pattern Recognition (CVPR)}, pages 770--778, 2016.

\bibitem[Hinton et~al.(2012{\natexlab{a}})Hinton, Srivastava, and Swersky]{hinton2012minibatch}
Geoffrey Hinton, Nitish Srivastava, and Kevin Swersky.
\newblock Neural networks for machine learning: Lecture 6a---overview of mini-batch gradient descent.
\newblock Coursera lecture slides, 2012{\natexlab{a}}.
\newblock URL \url{https://www.cs.toronto.edu/~hinton/coursera/lecture6/lec6.pdf}.

\bibitem[Hinton et~al.(2012{\natexlab{b}})Hinton, Srivastava, and Swersky]{hinton2012rms}
Geoffrey Hinton, Nitish Srivastava, and Kevin Swersky.
\newblock Neural networks for machine learning: Lecture 6e---{RMSprop}: Divide the gradient by a running average of its recent magnitude.
\newblock Coursera lecture slides, 2012{\natexlab{b}}.
\newblock URL \url{https://www.cs.toronto.edu/~hinton/coursera/lecture6/lec6.pdf}.

\bibitem[Hoerl and Kennard(1970)]{hoerl1970ridge}
Arthur~E. Hoerl and Robert~W. Kennard.
\newblock Ridge regression: Biased estimation for nonorthogonal problems.
\newblock \emph{Technometrics}, 12\penalty0 (1):\penalty0 55--67, 1970.

\bibitem[Kingma and Ba(2015)]{Adam2015iclr}
Diederik~P. Kingma and Jimmy Ba.
\newblock {Adam}: {A} method for stochastic optimization.
\newblock In \emph{International Conference on Learning Representations}, 2015.

\bibitem[Krizhevsky(2009)]{krizhevsky2009cifar}
Alex Krizhevsky.
\newblock Learning multiple layers of features from tiny images.
\newblock Technical report, University of Toronto, 2009.
\newblock URL \url{https://www.cs.toronto.edu/~kriz/learning-features-2009-TR.pdf}.

\bibitem[Krizhevsky et~al.(2012)Krizhevsky, Sutskever, and Hinton]{NIPS2012_alexnet}
Alex Krizhevsky, Ilya Sutskever, and Geoffrey~E Hinton.
\newblock {ImageNet} classification with deep convolutional neural networks.
\newblock In \emph{Advances in Neural Information Processing Systems}, volume~25, 2012.

\bibitem[LeCun et~al.(1998)LeCun, Bottou, Bengio, and Haffner]{lecun1998gradient}
Yann LeCun, L{\'e}on Bottou, Yoshua Bengio, and Patrick Haffner.
\newblock Gradient-based learning applied to document recognition.
\newblock \emph{Proceedings of the IEEE}, 86\penalty0 (11):\penalty0 2278--2324, 1998.

\bibitem[Loshchilov and Hutter(2019)]{AdamW}
Ilya Loshchilov and Frank Hutter.
\newblock Decoupled weight decay regularization.
\newblock In \emph{International Conference on Learning Representations}, 2019.

\bibitem[Luo et~al.(2023)Luo, Shen, Dangovski, and Solja{\v{c}}i{\'c}]{luo2023quack}
Di~Luo, Jiayu Shen, Rumen Dangovski, and Marin Solja{\v{c}}i{\'c}.
\newblock Qu{ACK}: Accelerating gradient-based quantum optimization with {Koopman} operator learning.
\newblock In \emph{Advances in Neural Information Processing Systems}, volume~36, 2023.

\bibitem[Manojlovi{\'c} et~al.(2020)Manojlovi{\'c}, Fonoberova, Mohr, Andrej{\v{c}}uk, Drma{\v{c}}, Kevrekidis, and Mezi{\'c}]{koopman_nn_analysis}
Iva Manojlovi{\'c}, Maria Fonoberova, Ryan Mohr, Aleksandr Andrej{\v{c}}uk, Zlatko Drma{\v{c}}, Yannis Kevrekidis, and Igor Mezi{\'c}.
\newblock Applications of {Koopman} mode analysis to neural networks.
\newblock \emph{arXiv preprint arXiv:2006.11765}, 2020.

\bibitem[Martens(2010)]{martens2010deep}
James Martens.
\newblock Deep learning via {Hessian}-free optimization.
\newblock In \emph{Proceedings of the 27th International Conference on Machine Learning}, pages 735--742, 2010.

\bibitem[Mezi{\'c}(2005)]{Mezic2005}
Igor Mezi{\'c}.
\newblock Spectral properties of dynamical systems, model reduction and decompositions.
\newblock \emph{Nonlinear Dynamics}, 41\penalty0 (1--3):\penalty0 309--325, 2005.

\bibitem[Reddi et~al.(2018)Reddi, Kale, and Kumar]{AMSGrad}
Sashank~J. Reddi, Satyen Kale, and Sanjiv Kumar.
\newblock On the convergence of {Adam} and beyond.
\newblock In \emph{International Conference on Learning Representations}, 2018.

\bibitem[Redman et~al.(2022)Redman, Fonoberova, Mohr, Kevrekidis, and Mezi{\'c}]{redman2022pruning}
William~T. Redman, Maria Fonoberova, Ryan Mohr, Ioannis~G. Kevrekidis, and Igor Mezi{\'c}.
\newblock An operator theoretic view on pruning deep neural networks.
\newblock In \emph{International Conference on Learning Representations}, 2022.

\bibitem[Redman et~al.(2024)Redman, Bello-Rivas, Fonoberova, Mohr, Kevrekidis, and Mezi{\'c}]{Redman2024Identifying}
William~T. Redman, Juan Bello-Rivas, Maria Fonoberova, Ryan Mohr, Yannis~G. Kevrekidis, and Igor Mezi{\'c}.
\newblock Identifying equivalent training dynamics.
\newblock In \emph{Advances in Neural Information Processing Systems}, volume~37, 2024.

\bibitem[Robbins and Monro(1951)]{robbins1951stochastic}
Herbert Robbins and Sutton Monro.
\newblock A stochastic approximation method.
\newblock \emph{The Annals of Mathematical Statistics}, 22\penalty0 (3):\penalty0 400--407, 1951.

\bibitem[Rowley et~al.(2009)Rowley, Mezi{\'c}, Bagheri, Schlatter, and Henningson]{Rowleyetal2009DMD}
Clarence~W. Rowley, Igor Mezi{\'c}, Shervin Bagheri, Philipp Schlatter, and Dan~S. Henningson.
\newblock Spectral analysis of nonlinear flows.
\newblock \emph{Journal of Fluid Mechanics}, 641:\penalty0 115--127, 2009.

\bibitem[Rumelhart et~al.(1986)Rumelhart, Hinton, and Williams]{rumelhart1986backpropagation}
David~E. Rumelhart, Geoffrey~E. Hinton, and Ronald~J. Williams.
\newblock Learning representations by back-propagating errors.
\newblock \emph{Nature}, 323:\penalty0 533--536, 1986.

\bibitem[Russakovsky et~al.(2015)Russakovsky, Deng, Su, Krause, Satheesh, Ma, Huang, Karpathy, Khosla, Bernstein, Berg, and Fei-Fei]{russakovsky2015imagenet}
Olga Russakovsky, Jia Deng, Hao Su, Jonathan Krause, Sanjeev Satheesh, Sean Ma, Zhiheng Huang, Andrej Karpathy, Aditya Khosla, Michael Bernstein, Alexander~C. Berg, and Li~Fei-Fei.
\newblock {ImageNet} large scale visual recognition challenge.
\newblock \emph{International Journal of Computer Vision}, 115\penalty0 (3):\penalty0 211--252, 2015.

\bibitem[Su et~al.(2016)Su, Boyd, and Cand{\`e}s]{su2016differential}
Weijie Su, Stephen Boyd, and Emmanuel~J. Cand{\`e}s.
\newblock A differential equation for modeling {Nesterov}'s accelerated gradient method: Theory and insights.
\newblock \emph{Journal of Machine Learning Research}, 17\penalty0 (153):\penalty0 1--43, 2016.

\bibitem[Sutskever et~al.(2013)Sutskever, Martens, Dahl, and Hinton]{SGD_M}
Ilya Sutskever, James Martens, George Dahl, and Geoffrey Hinton.
\newblock On the importance of initialization and momentum in deep learning.
\newblock In \emph{Proceedings of the 30th International Conference on Machine Learning}, volume~28 of \emph{Proceedings of Machine Learning Research}, pages 1139--1147. PMLR, 2013.

\bibitem[Tano et~al.(2020)Tano, Portwood, and Ragusa]{tano2020dmd}
Mauricio~E. Tano, Gavin~D. Portwood, and Jean~C. Ragusa.
\newblock Accelerating training in artificial neural networks with dynamic mode decomposition.
\newblock \emph{arXiv preprint arXiv:2006.14371}, 2020.

\bibitem[{TorchVision maintainers and contributors}(2016)]{torchvision2016}
{TorchVision maintainers and contributors}.
\newblock {TorchVision}: {PyTorch}'s computer vision library.
\newblock GitHub repository, 2016.
\newblock URL \url{https://github.com/pytorch/vision}.

\bibitem[Wang et~al.(2026{\natexlab{a}})Wang, Tang, Harris, Qi, Wilson, and Mezi{\'c}]{wang2026iclr}
Fanqi Wang, Weisheng Tang, Landon Harris, Hairong Qi, Dan Wilson, and Igor Mezi{\'c}.
\newblock Predictive differential training guided by training dynamics.
\newblock In \emph{International Conference on Learning Representations}, 2026{\natexlab{a}}.

\bibitem[Wang et~al.(2026{\natexlab{b}})Wang, Liu, Wu, Jin, Chen, Xu, and Miao]{wang2026lineardynamicsrlvrtraining}
Tianle Wang, Jiayu Liu, Zhongyuan Wu, Shenghao Jin, Wei Chen, Hao Xu, and Ning Miao.
\newblock Linear dynamics in the {RLVR} training of large language models.
\newblock \emph{arXiv preprint arXiv:2601.04537}, 2026{\natexlab{b}}.
\newblock URL \url{https://arxiv.org/abs/2601.04537}.

\bibitem[Wei et~al.(2026)Wei, Zhu, Chen, Huang, Huang, and Meng]{wei2026needminimalrlvrtraining}
Zhepei Wei, Xinyu Zhu, Wei-Lin Chen, Chengsong Huang, Jiaxin Huang, and Yu~Meng.
\newblock You only need minimal {RLVR} training: Extrapolating {LLMs} via rank-1 trajectories.
\newblock \emph{arXiv preprint arXiv:2605.21468}, 2026.
\newblock URL \url{https://arxiv.org/abs/2605.21468}.

\bibitem[Wibisono et~al.(2016)Wibisono, Wilson, and Jordan]{wibisono2016variational}
Andre Wibisono, Ashia~C. Wilson, and Michael~I. Jordan.
\newblock A variational perspective on accelerated methods in optimization.
\newblock \emph{Proceedings of the National Academy of Sciences}, 113\penalty0 (47):\penalty0 E7351--E7358, 2016.

\bibitem[Williams et~al.(2015)Williams, Kevrekidis, and Rowley]{Williamsetal2015EDMD}
Matthew~O. Williams, Ioannis~G. Kevrekidis, and Clarence~W. Rowley.
\newblock A data-driven approximation of the {Koopman} operator: Extending dynamic mode decomposition.
\newblock \emph{Journal of Nonlinear Science}, 25\penalty0 (6):\penalty0 1307--1346, 2015.

\bibitem[Zeiler(2012)]{Adadelta2012}
Matthew~D Zeiler.
\newblock {ADADELTA}: An adaptive learning rate method.
\newblock \emph{arXiv preprint arXiv:1212.5701}, 2012.

\end{thebibliography}

%%%%%%%%%%%%%%%%%%%%%%%%%%%%%%%%%%%%%%%%%%%%%%%%%%%%%%%%%%%%

\appendix
\section{Appendix}
\subsection{Detailed Related Work} \label{detailed_related_work}
Recent work has leveraged Koopman operator theory as a tool for improving and analysing machine learning systems, with applications including network pruning \cite{redman2022pruning}, explainability \cite{Redman2024Identifying}, and the analysis of neural network training dynamics \cite{koopman_nn_analysis}. A particularly relevant line of work views neural network optimisation itself as a dynamical system and uses Koopman operator to extrapolate parameter trajectories during training. In this setting, \cite{redman2020kot, tano2020dmd, wang2026iclr} apply Dynamic Mode Decomposition (DMD) to sequences of network parameters, yielding finite-dimensional approximations of Koopman operators that are then used to predict future parameter states.

Existing approaches target different practical obstacles in Koopman-based training acceleration. To reduce the cost of fitting Koopman operators in high-dimensional parameter spaces, \cite{redman2020kot} partitions network parameters into smaller subsets and fits a separate operator to each subset. To improve robustness to noise and poorly conditioned snapshot data, \cite{tano2020dmd} incorporates truncated singular value decomposition into the DMD procedure. To assess when extrapolated parameters should be trusted, \cite{wang2026iclr} introduces a weight-level fidelity measure that enables selective extrapolation. However, prior work suggests that standard DMD-based acceleration remains less effective when combined with adaptive optimisers such as Adam.

In practice, this limitation reflects several broader challenges. First, widely used adaptive optimisers such as Adam introduce nonlinear, history-dependent update dynamics through their internal moment estimates, making parameter trajectories difficult to approximate with a fixed linear operator acting directly on the parameter space. Second, because these methods typically rely on stochastic mini-batch gradients \cite{robbins1951stochastic, bottou2010SGD}, the resulting parameter trajectories are noisy, which complicates the estimation of reliable dynamical models from snapshot data. Figure~\ref{fig:intro_cifar_alexnet_adam} illustrates this gap on CIFAR-10 with AlexNet and Adam. The parameter-only Koopman baseline \cite{redman2020kot} becomes unstable after prediction is applied, with
training loss increasing and accuracy collapsing, whereas the proposed method reaches the optimiser's best loss and accuracy earlier in wall-clock time. This motivates our augmented and safeguarded formulation: effective Koopman acceleration must model the optimiser-dependent training state and decide adaptively when, and for how long, Koopman prediction can be trusted. Third, existing Koopman-based approaches often estimate the operator from stored histories of parameter states, leading to substantial memory overhead for large-scale models. Reducing the amount of trajectory data required for operator estimation is therefore important for both memory efficiency and computational scalability. Motivated by these limitations, we propose a training algorithm designed to improve the reliability and efficiency of Koopman-based parameter extrapolation.

\cite{luo2023quack} extends this framework to quantum optimisation and introduces sliding-window DMD to better capture underlying nonlinear dynamics.  Moreover, although sliding-window DMD enhances modeling capacity, it introduces additional computational and memory overhead, and it may not be an efficient way of memorizing the past.

\subsection{Computational Complexity Analysis} \label{computational_complexity_analysis}
In our implementation, the Koopman procedure follows the node-partitioning strategy described in \cite{redman2020kot}. Rather than constructing a single dense Koopman operator over the entire augmented network state, we divide the state into smaller blocks and estimate an independent Koopman operator for each block.

Suppose that \(N\) neural-network parameters are included in the Koopman procedure and partitioned into \(B\) blocks, each containing \(q\) parameters, such that \(N=Bq\). For Adam, each block has augmented-state dimension
\[
n_b=3q,
\]
corresponding to the parameters and their first- and second-moment states. Let \(L\) denote the number of collected snapshots, \(H\) the rollout horizon, and \(N_H\) the number of candidate horizons evaluated by the safeguarding mechanism.

For each block, Koopman-operator estimation requires
\[
O(n_b^2L+n_b^3)
\]
operations. Estimating all block-wise operators therefore requires
\[
O\!\left(B(n_b^2L+n_b^3)\right).
\]
By contrast, constructing a single dense operator over the full Adam-augmented state of dimension \(3N\) would require
\[
O\!\left(9N^2L+27N^3\right)
\]
operations and would store \(9N^2\) operator entries.

The memory and computational costs of the implemented Koopman procedure are summarized below:

\begin{table}[h]
\centering
\begin{tabular}{lcc}
\toprule
Component & Memory cost & Computational cost \\
\midrule
Snapshot storage
& \(O(Bn_bL)\)
& -- \\
Koopman operator estimation
& \(O(Bn_b^2)\)
& \(O(B(n_b^2L+n_b^3))\) \\
Koopman rollout
& \(O(Bn_b)\)
& \(O(BHn_b^2)\) \\
Safeguarding
& \(O(N_HBn_b)\)
& \(O(N_HC_{\mathrm{eval}})\) \\
\bottomrule
\end{tabular}
\end{table}

The block-wise operators contain
\[
Bn_b^2
=
B(3q)^2
=
9Nq
\]
entries in total, rather than \(9N^2\). Thus, for a fixed block size \(q\), operator storage scales linearly with the number of parameters included in the Koopman process. The overall cost is controlled by the selected Koopman-state dimension, block size, number of snapshots, rollout horizon, and number of safeguarding candidates.

\subsection{Convergence Analysis}
\label{A: convergence analysis}
Let \(\mathcal L:\mathbb R^N\to\mathbb R\) denote the training objective, where \(N\) is the number of trainable parameters. Assume that \(\mathcal L\) has an \(L\)-Lipschitz continuous gradient, i.e.,
\[
\|\nabla\mathcal L(\boldsymbol{\theta})-\nabla\mathcal L(\boldsymbol{\theta}')\|
\leq L\|\boldsymbol{\theta}-\boldsymbol{\theta}'\|,
\qquad
\forall\,\boldsymbol{\theta},\boldsymbol{\theta}'\in\mathbb R^N.
\]
For this analysis, the safeguard loss coincides with \(\mathcal L\).

Consider one Koopman acceleration process with a data-collection window \([t_1,t_2]\). As in Section \ref{sec:multistep_koopman}, let
\[
t_2=t_1+Md
\]for some integer \(M\), where \(d\) is the snapshot stride. The augmented states retained for Koopman operator estimation are
\[
\mathbf{x}_{t_1},\,
\mathbf{x}_{t_1+d},\,
\mathbf{x}_{t_1+2d},\,
\ldots,\,
\mathbf{x}_{t_2}.
\]The stride determines which states are retained as snapshots. The optimizer still performs an update at every iteration \(t=t_1,\ldots,t_2-1\). We consider the gradient-descent update
\[
\boldsymbol{\theta}_{t+1}
=
\boldsymbol{\theta}_t-\eta\nabla\mathcal L(\boldsymbol{\theta}_t),
\qquad
t=t_1,\ldots,t_2-1,
\]with a fixed learning rate satisfying
\[
0<\eta\leq\frac{1}{L}.
\]

After the data-collection phase, the fitted \(d\)-step Koopman operator generates
\[
\hat{\mathbf{x}}_0=\mathbf{x}_{t_2},
\qquad
\hat{\mathbf{x}}_{h+1}=K_d\hat{\mathbf{x}}_h,
\quad h=0,\ldots,H-1.
\]The corresponding parameter candidates are
\[
\hat{\boldsymbol{\theta}}_h=P_\theta\hat{\mathbf{x}}_h,
\qquad
h=0,\ldots,H.
\]Define the candidate set
\[
\mathcal C
=
\{\hat{\boldsymbol{\theta}}_0,\hat{\boldsymbol{\theta}}_1,\ldots,\hat{\boldsymbol{\theta}}_H\},
\qquad
\hat{\boldsymbol{\theta}}_0=\boldsymbol{\theta}_{t_2}.
\]

The safeguard selects
\[
\boldsymbol{\theta}_{\mathrm{opt}}
\in
\operatorname*{arg\,min}_{\boldsymbol{\theta}\in\mathcal C}
\mathcal L(\boldsymbol{\theta}),
\]with ties resolved by selecting the smallest prediction horizon.

\subsubsection{Descent during data collection}
Since \(\mathcal L\) has an \(L\)-Lipschitz continuous gradient, the standard descent lemma gives
\[
\mathcal L(\boldsymbol{\theta}+p)
\leq
\mathcal L(\boldsymbol{\theta})
+
\langle\nabla\mathcal L(\boldsymbol{\theta}),p\rangle
+
\frac{L}{2}\|p\|^2,
\qquad
\forall\,\boldsymbol{\theta},p\in\mathbb R^N.
\]For the gradient update at iteration \(t\), define
\[
p_t
:=
\boldsymbol{\theta}_{t+1}-\boldsymbol{\theta}_t
=
-\eta\nabla\mathcal L(\boldsymbol{\theta}_t).
\]Applying the descent lemma with \(\boldsymbol{\theta}=\boldsymbol{\theta}_t\) and \(p=p_t\), we obtain
\[
\begin{aligned}
\mathcal L(\boldsymbol{\theta}_{t+1})
&\leq
\mathcal L(\boldsymbol{\theta}_t)
+
\left\langle
\nabla\mathcal L(\boldsymbol{\theta}_t),
-\eta\nabla\mathcal L(\boldsymbol{\theta}_t)
\right\rangle
+
\frac{L}{2}
\left\|-\eta\nabla\mathcal L(\boldsymbol{\theta}_t)\right\|^2\\
&=
\mathcal L(\boldsymbol{\theta}_t)
-
\eta
\left(
1-\frac{L\eta}{2}
\right)
\|\nabla\mathcal L(\boldsymbol{\theta}_t)\|^2.
\end{aligned}
\]Since \(0<\eta\leq1/L\),
\[
\eta
\left(
1-\frac{L\eta}{2}
\right)
\geq
\frac{\eta}{2}>0.
\]

Summing this inequality from \(t=t_1\) to \(t=t_2-1\), the intermediate objective values cancel, yielding
\[
\mathcal L(\boldsymbol{\theta}_{t_2})
\leq
\mathcal L(\boldsymbol{\theta}_{t_1})
-
\frac{\eta}{2}
\sum_{t=t_1}^{t_2-1}
\|\nabla\mathcal L(\boldsymbol{\theta}_t)\|^2.
\]Notice that the summation contains every optimizer update between \(t_1\) and \(t_2\), rather than only the iterations at which snapshots are retained.

\subsubsection{Non-increase under safeguarding and convergence}
The zero-horizon candidate is the latest optimizer iterate:
\[
\hat{\boldsymbol{\theta}}_0=\boldsymbol{\theta}_{t_2}.
\]Since \(\hat{\boldsymbol{\theta}}_0\in\mathcal C\), the safeguard selection satisfies
\[
\begin{aligned}
\mathcal L(\boldsymbol{\theta}_{\mathrm{opt}})
&=
\min_{\boldsymbol{\theta}\in\mathcal C}\mathcal L(\boldsymbol{\theta})\\
&\leq
\mathcal L(\hat{\boldsymbol{\theta}}_0)\\
&=
\mathcal L(\boldsymbol{\theta}_{t_2}).
\end{aligned}
\]

Combining this inequality with the decrease accumulated during the data-collection phase gives
\[
\mathcal L(\boldsymbol{\theta}_{\mathrm{opt}})
\leq
\mathcal L(\boldsymbol{\theta}_{t_1})
-
\frac{\eta}{2}
\sum_{t=t_1}^{t_2-1}
\|\nabla\mathcal L(\boldsymbol{\theta}_t)\|^2.
\]

Thus, one complete Koopman process, including both data collection and safeguarded prediction, cannot increase the empirical training objective. This conclusion does not require the estimated Koopman operator to be accurate: an unreliable prediction is rejected whenever its objective value exceeds that of the zero-horizon candidate.

After the safeguard selection, the next data-collection phase starts from \(\theta_{\mathrm{opt}}\). Therefore, the preceding inequality can be applied successively to every Koopman process in the training run, the objective value at the end of one process is no greater than the objective value at its beginning.

Since \(\mathcal L\) is bounded below, the total decrease over an infinite sequence of optimizer updates is finite, that is 
\[
\sum_{t=0}^{\infty}
\|\nabla\mathcal L(\boldsymbol{\theta}_t)\|^2
<\infty,
\]
where \(t\) counts the standard optimizer updates and each accepted Koopman candidate is used as the starting parameter for the subsequent update. Since every term in the series is non-negative,
\[
\|\nabla\mathcal L(\boldsymbol{\theta}_t)\|
\longrightarrow0.
\]
Hence, the method converges to first-order stationarity. This analysis shows that safeguarding preserves the first-order convergence guarantee of gradient descent without requiring an accuracy assumption on the Koopman predictor.

\subsection{Definition of the Safeguard Loss}
\label{app:safeguard_loss}
Consider the $k$-th Koopman acceleration process during a training run. The extrapolated parameter candidate set
\[
    \mathcal{C}_k
    =
    \{\hat{\boldsymbol{\theta}}_{k,0},\hat{\boldsymbol{\theta}}_{k,1},
      \ldots,\hat{\boldsymbol{\theta}}_{k,H}\}
\]
is generated and fixed before the safeguard mini-batch is sampled, where $H$ denotes the maximum prediction horizon. After candidate generation, we draw a fresh mini-batch $B_k$ randomly from the training set. 

The safeguard loss used in the $k$-th Koopman process is the empirical
loss on $B_k$:
\[
    \mathcal{L}_{\mathrm{safe}}^{(k)}(\boldsymbol{\theta})
    :=
    \frac{1}{|B_k|}
    \sum_{z\in B_k} \ell(\boldsymbol{\theta};z),
\]
where $\ell(\boldsymbol{\theta};z)$ denotes the loss of the model with parameters
$\boldsymbol{\theta}$ on sample $z$. The selected candidate is therefore
\[
    \boldsymbol{\theta}_{\mathrm{opt}}^{(k)}
    \in
    \arg\min_{\boldsymbol{\theta}\in\mathcal{C}_k}
    \mathcal{L}_{\mathrm{safe}}^{(k)}(\boldsymbol{\theta}).
\]
If multiple candidates attain the same minimum value, the candidate with the smallest prediction horizon is selected. A new safeguard mini-batch is randomly sampled for every Koopman process. 

Note that Section~\ref{sec:safeguard} describes a single Koopman acceleration process. For notational simplicity, we omit the process index there. In this appendix, we introduce the subscript \(k\) to distinguish different Koopman acceleration processes within the same training run and to emphasize that a fresh safeguard mini-batch \(B_k\) is sampled independently for each process.

\subsection{Measurement Protocol}
\textbf{Peak GPU memory.}
Peak GPU memory is measured using the maximum allocated CUDA memory reported by PyTorch (\texttt{torch.cuda.max\_memory\_allocated()}). We measure this quantity separately for each training epoch and for the operator-fitting, rollout, and safeguard-evaluation stages of each Koopman attempt. The peak-memory statistics are reset before each measurement interval. The overall peak is computed in post-processing as the maximum across all recorded intervals. The net GPU memory overhead is the difference between the overall peak of the Koopman-accelerated run and that of the corresponding standard-optimiser run.

\textbf{CPU memory overhead.} During each data-collection phase, the augmented-state snapshots used for Koopman operator estimation are stored as NumPy arrays in CPU memory. The CPU memory overhead is computed as the sum of the memory occupied by all snapshot arrays retained during that phase.

\textbf{Time per Koopman process.}
The time per Koopman process is the wall-clock time required for one complete acceleration attempt. It comprises Koopman operator fitting, multi-step rollout, and safeguard evaluation, but excludes the standard optimiser updates used to collect the snapshots. We report both the time spent in each component and their sum. Nevertheless, all reported end-to-end training times include the complete data-collection and Koopman-processing costs.

\textbf{Selected prediction horizon.}
\(H_{\mathrm{best}}\) denotes the prediction horizon selected by the safeguard mechanism. A value of \(H_{\mathrm{best}}=0\) indicates that all extrapolated candidates are rejected and that the current optimiser iterate is retained. For experiments with multiple random seeds, we pool the \(H_{\mathrm{best}}\) values from all accepted attempts across all runs and report their mean and standard deviation. Rejected attempts, for which \(H_{\mathrm{best}}=0\), are excluded when computing the mean and the standard deviation.

\textbf{Koopman attempts.}
The number of Koopman attempts is the number of times the complete acceleration procedure—comprising operator fitting, rollout, and safeguard evaluation—is invoked during a training run.

\textbf{Acceptance rate.} A Koopman attempt is considered accepted if the safeguard mechanism selects a nonzero prediction horizon, \(H_{\mathrm{best}}>0\). If \(H_{\mathrm{best}}=0\), the predicted candidates are rejected and the current optimiser state is retained. For each training run, the acceptance rate is defined as
\[
\text{Acceptance rate}
=
\frac{\text{number of accepted Koopman attempts}}
{\text{total number of Koopman attempts}}
\times 100\%.
\]For experiments with multiple random seeds, we compute the acceptance rate separately for each run and report the mean and standard deviation across seeds.

All profiling experiments are conducted on a single NVIDIA GeForce RTX 4090 GPU, thereby avoiding distributed communication overhead when measuring peak memory usage and runtime.

\subsection{Analysis of Framework Components via Ablation}\label{A:ablation}

To examine the role of each component and how the components complement one another in enabling reliable and computationally efficient extrapolation, we conduct a cumulative ablation study on MNIST using an FCN with dropout trained with Adam. Starting from a parameter-only Koopman baseline, we successively introduce multi-horizon safeguarding, optimiser-state augmentation, strided multi-step dynamics, and ridge-regularised DMD. Table~\ref{tab:ablation} summarises the results, with each comparison showing the incremental effect of adding a component to those already included.

\begin{table}[h]
\centering
\caption{Ablation study of the proposed components. \(\dagger\) indicates that the parameter-only baseline terminates early because of numerical instability during DMD fitting. The value $H_{best}$ denotes the horizon selected by the safeguarding mechanism and is therefore not defined for the parameter-only baseline. Similarly, the acceptance rate is only defined when the safeguarding mechanism is applied.}
\label{tab:ablation}
\small
\setlength{\tabcolsep}{3pt}
\renewcommand{\arraystretch}{1.15}
\resizebox{1.\textwidth}{!}{
\begin{tabular}{lcccccccc}
\toprule
Method &
Test Acc.\% &
Time/s & Peak memory/MB & CPU overhead/MB & Process time per Koopman process & $H_{best}$ & Koopman attempts & Acceptance \% \\
\midrule
Parameter-only (baseline)
    & $94.04^\dagger$ & 95.2 & \textbf{96.5} & 393.7 & $2.9 \pm 0.07$  & -- & $4^\dagger$ & -- \\
+ multi-horizon safeguard
    & 98.25 & 157.23 & \textbf{96.5} & 393.7 & $4.52 \pm 0.21$ & 0 & 6 & 0 \\
+ optimizer states
    & 98.21 & 136.49 & 293.2 & 1181 & $7.77\pm 0.131$ & $30$ & 6 & 16.7 \\
+ striding
    & \textbf{98.31} & 123.27 & 277.1 & \textbf{148.0} & $8.58 \pm 0.26$ & 5 & 6 & 66.7 \\
+ ridge regression for DMD (Full method) & 98.27 & \textbf{111.82} & 277.1 & \textbf{148.0} & $\mathbf{2.33 \pm 0.13}$ & $\mathbf{34 \pm 14}$ & 6 & \textbf{83.3} \\
\bottomrule
\end{tabular}}
\end{table}

\paragraph{Multi-horizon safeguarding.}
A learned Koopman operator can generate extrapolation candidates at multiple horizons, but the predictions alone do not indicate whether any candidate would improve upon the current iterate or which candidate would offer the greatest improvement. Our safeguard therefore adaptively selects the horizon with the lowest safeguard loss, rejecting all candidates if none improves upon the current iterate. In the ablation study, the parameter-only baseline terminates early due to numerical instability during DMD fitting, whereas the safeguarded configuration completes training but rejects all extrapolation candidates. This highlights the role and limitation of safeguarding: it screens unreliable predictions but does not itself improve their fidelity, motivating a richer dynamical representation.

\paragraph{Optimiser-state augmentation.}
Adaptive optimisers such as Adam determine future updates using both the parameters and internal states, including first- and second-moment estimates. Fitting an operator solely to the parameter trajectory omits information relevant to its subsequent evolution. Augmenting the state addresses this representational limitation. In the ablation, adding optimiser states enables accepted extrapolation and reduces total runtime while maintaining similar test accuracy, consistent with more useful predictions. These benefits come with increased memory requirements and operator-processing costs, motivating a more economical snapshot construction.

\paragraph{Strided multi-step dynamics.}
Our strided construction learns the net evolution over several optimiser steps while requiring fewer snapshots for a fixed temporal window. Adding striding substantially reduces snapshot-storage overhead and increases the acceptance rate, yielding a further reduction in total runtime. The improved acceptance is consistent with the intuition that modelling evolution over longer intervals reduces sensitivity to individual mini-batch fluctuations. Despite a slight increase in processing time per Koopman attempt, striding reduces storage overhead and total runtime while enabling more frequent acceptance of extrapolation candidates. Appendix \ref{Stride sensitivity} further examines how the snapshot stride affects computational costs and extrapolation behaviour within the full method.

\paragraph{Ridge-regularised DMD.}
We incorporate ridge regularisation into DMD fitting to improve numerical stability~\cite{hastie2009elements,hoerl1970ridge}. In the final ablation step, ridge-regularised DMD substantially reduces operator-processing time and further increases the acceptance rate. The full method achieves the shortest runtime among configurations with comparable test accuracy.

Overall, the ablation supports complementary roles for the proposed components: safeguarding controls whether extrapolation is used, state augmentation improves the dynamical representation, striding reduces storage overhead and improves candidate acceptance, and ridge-regularised DMD improves numerical stability and reduces operator-processing costs. Their combination enables more frequently accepted extrapolation and lower total runtime.

\subsection{Empirical end-to-end overhead accounting.}
\label{App: multi-seed and overhead}
We report additional results across multiple random seeds for the MNIST and CIFAR-10 experiments. The end-to-end wall-clock times in Tables~\ref{tab:small_model_runtime} and~\ref{tab:small_model_overhead} include all costs induced by the Koopman procedure. Runtime reductions are computed relative to the optimiser without Koopman acceleration for each seed and reported as mean $\pm$ standard deviation across seeds. The reported time-to-target reductions therefore reflect net speedups after accounting for this overhead.

\begin{table}[h]
\centering
\caption{Time-to-target performance comparison across five random seeds. Results are reported as mean $\pm$ standard deviation. $\dagger$ The parameter-only baseline reached the optimiser-defined target in only 2 out of 5 runs. %\textcolor{blue}{explain why this is very different than Figure 1}
}
\label{tab:small_model_runtime}
\small
\setlength{\tabcolsep}{4pt}
\resizebox{1.\textwidth}{!}{
\begin{tabular}{lllcccccccc}
\toprule
\multirow{2}{*}{Dataset} 
& \multirow{2}{*}{Model} 
& \multirow{2}{*}{Optimiser}
& \multicolumn{3}{c}{TTB-Loss (s)}
& \multicolumn{3}{c}{TTB-Acc (s)}
& \multicolumn{2}{c}{Runtime Reduction (\%)} \\
\cmidrule(lr){4-6} \cmidrule(lr){7-9} \cmidrule(lr){10-11}
& & 
& Optimiser & Baseline & Ours
& Optimiser & Baseline & Ours
& Train Loss & Val. Acc. \\
\midrule

CIFAR10
& ConvNet   & AdamW   & $310.59 \pm 8.04$ \ & $270.60 \pm 3.90$  & $197.06 \pm 3.05$  & $309.34 \pm 11.36$ & $257.0\pm 21.43$ &  $190.88 \pm 45.76$ & \textbf{$36.51 \pm 1.99$} & $38.71 \pm 12.71$  \\ 
MNIST
& FCN-dropout & Adam & $127.58 \pm 0.81$ & $ 2/5 \mathrm{\ reached}^{\dagger}$ & $107.90 \pm 5.38$ & $93.83 \pm 20.06$ & $2/5 \mathrm{\ reached}^{\dagger}$ &  $62.05 \pm 22.64$ & $15.40 \pm 4.69$& $33.71 \pm 17.80$ \\
\bottomrule
\end{tabular}}

\end{table}

\begin{table}[h]
\centering
\caption{Memory usage and computational overhead of full-state Koopman acceleration on MNIST and CIFAR-10 across five random seeds.}
\label{tab:small_model_overhead}
\small
\setlength{\tabcolsep}{4pt}
\resizebox{1.\textwidth}{!}{
\begin{tabular}{llccccccccccccc}
\toprule
\multirow{2}{*}{Dataset} 
& \multirow{2}{*}{Model}
& \multicolumn{3}{c}{Net Peak GPU memory/MB} & \multicolumn{3}{c}{Peak GPU memory in Koopman stage/MB} & \multirow{2}{*}{CPU overhead} & \multicolumn{4}{c}{Process time per Koopman process/s} \\
\cmidrule(lr){3-5} 
\cmidrule(lr){6-8}
\cmidrule(lr){10-13} 
& 
& Optimiser & Ours & Overhead & Fitting & Rollout & Safeguard & & Fitting & Rollout & Safeguard & Total\\
\midrule

CIFAR10
& ConvNet & 1090 & 6712 & 5622 & 2473 & 6712 & 2911 & 11.6 GB & $3.6 \pm 0.35$ & $1.05 \pm 0.15$  & $3.33 \pm 0.21$ & $7.98 \pm 0.44$ \\
MNIST & FCN-dropout & 23.56 & 277.08 & 253.52 & 99.15 & 277.08 & 93.14 & 110.81 MB  & $0.29 \pm 0.087$ & $0.17 \pm 0.03$ & $1.85 \pm 0.21$ & $2.31 \pm 0.19$\\
\bottomrule
\end{tabular}}

\end{table}

Tables~\ref{tab:small_model_runtime} and~\ref{tab:small_model_overhead} provide a breakdown of the time spent on operator fitting, rollout, and safeguard evaluation, together with CPU memory overhead and peak GPU memory usage. Table~\ref{tab:small_model_koopman_statistics} additionally reports Koopman attempts and safeguarding outcomes. The MNIST and CIFAR-10 experiments use full-state Koopman acceleration, incorporating all trainable parameters and their associated optimiser states, which contributes to their substantial memory requirements. For larger models, the Koopman state can instead be restricted to selected parameters or layers and their associated optimiser states, as demonstrated in the ResNet-50 experiment, to reduce computational and memory overhead.
\begin{table}[h]
\centering
\caption{Statistics of Koopman attempts and safeguarding outcomes across five random seeds.}
\label{tab:small_model_koopman_statistics}
\small
\setlength{\tabcolsep}{4pt}
\resizebox{1.\textwidth}{!}{
\begin{tabular}{llccccccccc}
\toprule
\multirow{2}{*}{Dataset} 
& \multirow{2}{*}{Model}
& \multirow{2}{*}{Optimizer}
& \multirow{2}{*}{Koopman attempts} & \multirow{2}{*}{Accepted attempts} & \multirow{2}{*}{Acceptance rate \%} & \multirow{2}{*}{$d_{eval}$}
& \multirow{2}{*}{$H$} & \multirow{2}{*}{$H_{best}$}
& \multirow{2}{*}{$N_{safe}$} \\
% \cmidrule(lr){3-4} 
& 
&   &  & & 
& & & \\
\midrule

CIFAR10
& ConvNet &  AdamW & 3 & $2.6 \pm 0.5$ & $86.67 \pm 16.33$ & 5 & 50 & $33.33 \pm 20.14$ & 500 \\ 
MNIST
& FCN-dropout & Adam & 6 & $5.8 \pm 0.4$ & $96.67 \pm 6.67$  & 5 & 50 & $33.79 \pm 17.30$ & 500\\
\bottomrule
\end{tabular}}

\end{table}

Here, $d_{\mathrm{eval}}$ denotes the candidate evaluation interval: within $\mathcal{C}_k$, the safeguard evaluates candidates at prediction horizons spaced $d_{\mathrm{eval}}$ steps apart. A smaller interval enables finer-grained horizon selection but requires more evaluations, whereas a larger interval reduces safeguard cost. $N_{\mathrm{safe}}$ denotes the number of training examples included in the safeguard set.

\subsection{Sensitivity to the Snapshot Stride}
\label{Stride sensitivity}
We evaluate the sensitivity of the proposed method to the snapshot stride $d$ on MNIST using an FCN with dropout trained with Adam. Each setting is evaluated over three random seeds, with the same snapshot-collection duration. As shown in Table \(\ref{table:sensitivity}\), test accuracy remains stable across the evaluated stride values. Increasing $d$ reduces the number of stored snapshots and the associated memory and operator-estimation overhead, although an excessively large stride may discard useful local trajectory information. In this experiment, \(d=8\) achieves the lowest end-to-end runtime, suggesting that a moderate stride provides a favourable balance between computational efficiency and temporal resolution.

\begin{table}[h]
\centering
\caption{Sensitivity to the snapshot stride \(d\). Results are reported as mean \(\pm\) standard deviation over three seeds.}\label{table:sensitivity}
\resizebox{1.\textwidth}{!}{
\begin{tabular}{lcccccccc}
\toprule
Stride $d$ &
Test Acc.\% &
Runtime/s & Peak memory/MB & CPU overhead/MB & Total process time per Koopman process & $H_{best}$ & Koopman attempts & Acceptance rate \% \\
\midrule
1
    & $98.1\pm0.03$ & $149.6 \pm 15.0$ & 274.36 & 1772.96 & $2.89 \pm 0.23$ & $5.83 \pm 4.49$ & 6 & $78 \pm 31.4$\\
2
    & $98.1 \pm 0.09$ & $141.4 \pm 41.4$ & 276.12 & 886.48 & $2.50 \pm 0.18$ & $45.8 \pm 7.68$ & 6 & 100 \\
4
    & $98.0 \pm 0.05$ & $131.4 \pm 21.8$ & 275.96 & 443.24 & $2.30 \pm 0.16$ & $47.5 \pm 7.12$ & 6 & 100\\
8
    & $98.1\pm0.01$ & $\mathbf{113.2 \pm 36.6}$ & 278.21 & 221.62 & $2.26 \pm 0.15$ & $40.8 \pm 15.1$ & 6 & 100\\
16
    & $98.1 \pm 0.02 $ & $126.8 \pm 20.4$ & 277.08 & \textbf{110.81} & $2.15 \pm 0.24$ & $26.7 \pm 16.8$ & 6 & 100\\
\bottomrule
\end{tabular}}
\end{table}

\section{Experiment Settings}
All experiments are run on GeForce RTX 4090 Graphics Cards.

\subsection{MNIST}
We evaluate two fully connected networks on MNIST. Each input image is flattened into a 784-dimensional vector. The first model, denoted FCN, has layer widths \(784 \rightarrow 20 \rightarrow 20 \rightarrow 20 \rightarrow 20 \rightarrow 10\). Its first hidden layer uses a sigmoid activation, while the remaining three hidden layers use ReLU activations. The second model, denoted FCN-dropout, has layer widths \(784 \rightarrow 128 \rightarrow 32 \rightarrow 10\), with each hidden layer followed by a ReLU activation and dropout with probability \(p=0.1\). Both models have a linear output layer producing 10 class logits.

All models are trained for 22 epochs with a batch size of 64. For Adam and AdamW, we use a learning rate of \(10^{-3}\), \((\beta_1,\beta_2)=(0.9,0.999)\), and \(\epsilon=10^{-8}\). Weight decay is set to zero for Adam and \(0.01\) for AdamW. For Adadelta, we use a learning rate of \(1.0\), \(\rho=0.9\), \(\epsilon=10^{-6}\), and zero weight decay. For the experiments in Section~\ref{Main experiments}, we use a snapshot stride of \(d=8\), recording one snapshot every eight optimiser steps over a three-epoch window. We set \(d_{\mathrm{eval}}=10\), \(H=100\), and the ridge regularisation coefficient \(\lambda = 10^{-4}\). The safeguard set consists of 500 training samples. Test accuracy for computing TTB-Accuracy is measured on the entire official CIFAR-10 test split.

% FCN: architecture (layers)\[
% 784 \rightarrow 20 \rightarrow 20 \rightarrow 20 \rightarrow 20 \rightarrow 10
% \]

% FCN-dropout: architecture (layers)\[
% 784 \rightarrow 128 \rightarrow 32 \rightarrow 10
% \]

\subsection{CIFAR-10}
We evaluate two convolutional architectures on CIFAR-10 \cite{krizhevsky2009cifar}, both taking \(3 \times 32 \times 32\) images as input. The first model, denoted ConvNet, comprises four convolutional blocks with channel widths \(3 \rightarrow 128 \rightarrow 256 \rightarrow 512 \rightarrow 512\). Each block consists of a \(3 \times 3\) convolution with stride 1 and padding 1, followed by batch normalisation and a ReLU activation. The first three blocks additionally apply \(2 \times 2\) max pooling with stride 2, reducing the spatial resolution from \(32 \times 32\) to \(4 \times 4\). Global average pooling produces a 512-dimensional feature vector, which is passed to a linear classifier with 10 outputs. ConvNet contains approximately 3.85 million trainable parameters.

The second model, denoted AlexNet, is an AlexNet-style architecture adapted to the native CIFAR-10 image resolution. Its feature extractor comprises five convolutional layers with channel widths \(3 \rightarrow 64 \rightarrow 192 \rightarrow 384 \rightarrow 256 \rightarrow 256\). All convolutions use \(3 \times 3\) kernels, stride 1, and padding 1, and are followed by ReLU activations. Max pooling with kernel size 2 and stride 2 is applied after the first, second, and fifth convolutional layers, yielding a \(256 \times 4 \times 4\) feature map. This feature map is flattened into a 4096-dimensional vector and passed through two fully connected hidden layers, each with 4096 units and a ReLU activation, followed by a linear classifier with 10 outputs. Dropout with probability \(p=0.5\) is applied before each hidden fully connected layer. Both models output 10 unnormalised class logits. 

For the experiments in Section~\ref{Main experiments}, they are trained for 40 epochs with a batch size of 128. We use a snapshot stride of \(d=2\) for ConvNet and \(d=4\) for AlexNet, recording one snapshot every two and four optimiser steps, respectively, over a three-epoch window. For Adam and AdamW, we use a learning rate of \(10^{-3}\), \((\beta_1,\beta_2)=(0.9,0.999)\), and \(\epsilon=10^{-8}\). Weight decay is set to zero for Adam and \(0.01\) for AdamW. We set \(d_{\mathrm{eval}}=5\), \(H=50\), and the ridge regularisation coefficient to \(\lambda=10^{-3}\). The safeguard set consists of 500 training samples. Test accuracy for computing TTB-Accuracy is measured on the entire official CIFAR-10 test split.  
% \textbf{ConvNet: architecture (layers).}

% \[
% 3 \times 32 \times 32
% \rightarrow 128
% \rightarrow 256
% \rightarrow 512
% \rightarrow 512
% \rightarrow 10
% \]

% The CIFAR-10 FCN takes a $3 \times 32 \times 32$ image as input. It uses four convolutional blocks, followed by global average pooling and a final linear layer for the ten classes.

% \textbf{AlexNet: architecture (layers).}

% \[
% 3 \times 32 \times 32
% \rightarrow 64
% \rightarrow 192
% \rightarrow 384
% \rightarrow 256
% \rightarrow 256
% \rightarrow 4096
% \rightarrow 4096
% \rightarrow 10
% \]

% The CIFAR-10 AlexNet takes a $3 \times 32 \times 32$ image as input. It uses five convolutional layers, followed by two large fully connected layers and a final output layer for the ten classes.

% Learning rate: 0.001 for AdamW, Adam, 1 for Adadelta, 0.1 for SGD.
% Batch size: 64 for MNIST, 128 for CIFAR-10.
% Epoch: 20 for MNIST, 40 for CIFAR-10.
% from where to start koopman:
\subsection{ImageNet-1K}
We evaluate ResNet-50 \cite{He_2016_CVPR_RESNET} on ImageNet-1K \cite{russakovsky2015imagenet} using the TorchVision implementation \cite{torchvision2016}. The network takes RGB images of size \(224\times224\) as input and comprises an initial \(7\times7\) convolution followed by max pooling and four residual stages containing \(3\), \(4\), \(6\), and \(3\) bottleneck blocks, respectively. Each bottleneck consists of \(1\times1\), \(3\times3\), and \(1\times1\) convolutions, with batch normalization, ReLU activations, and a residual connection. The four stages produce feature maps with \(256\), \(512\), \(1024\), and \(2048\) channels. Global average pooling yields a 2048-dimensional feature vector, which is mapped by a linear classifier to 1000 class logits. The model contains approximately \(25.6\) million parameters and does not use dropout.

The model is trained for 65 epochs with a batch size of 128 using SGD with momentum. We use an initial learning rate of \(0.05\), momentum of \(0.9\), and weight decay of \(10^{-4}\). The learning rate is multiplied by \(\gamma=0.2\) at epochs 30 and 60. We use a snapshot stride of \(d=100\), recording one snapshot every 100 optimiser steps over a three-epoch window. We set \(d_{\mathrm{eval}}=2\), \(H=20\), and the ridge regularisation coefficient to \(\lambda=10^{-3}\). The safeguard set consists of 5,000 training samples. Accuracy for computing TTB-Accuracy is measured on the entire official ImageNet-1K validation split, which serves as the test set in our experiments because the official test labels are not publicly available.
% ...

% \subsection{CIFAR-10}
% FCN: architecture (layers)...

% AlextNet: architecture (layers)...

% For different optimisers, what you use:

% Learning rate:
% Batch size:
% Epoch:
% from where to start koopman:

% ...
% \subsection{ImageNet}
% ResNet-50: architecture (layers)...

% Vig-base: architecture (layers)...

% For different optimisers, what you use:

% Learning rate:
% Batch size:
% Epoch:
% from where to start koopman:

% ...

\section{More Results}
\label{app:results}
\begin{figure}[H]
    \centering

    \begin{subfigure}{0.23\textwidth}
        \centering
        \includegraphics[width=\linewidth]{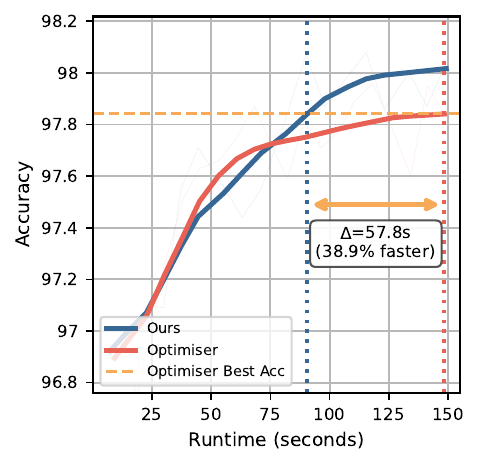}
    \end{subfigure}
    \hfill
    \begin{subfigure}{0.23\textwidth}
        \centering
        \includegraphics[width=\linewidth]{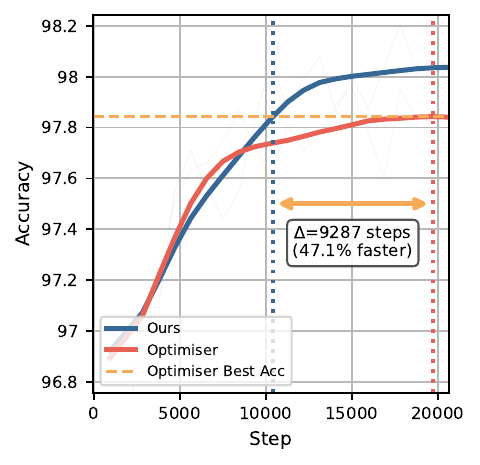}
    \end{subfigure}
    \hfill
    \begin{subfigure}{0.23\textwidth}
        \centering
        \includegraphics[width=\linewidth]{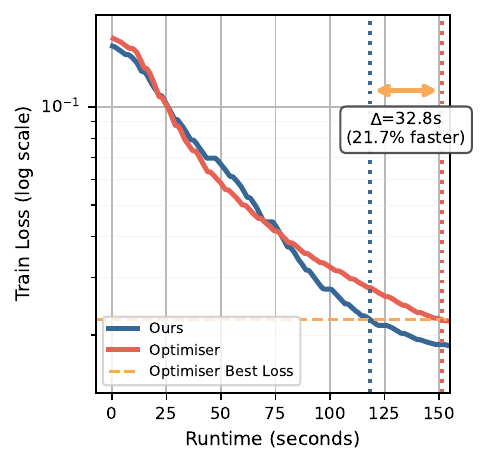}
    \end{subfigure}
    \hfill
    \begin{subfigure}{0.23\textwidth}
        \centering
        \includegraphics[width=\linewidth]{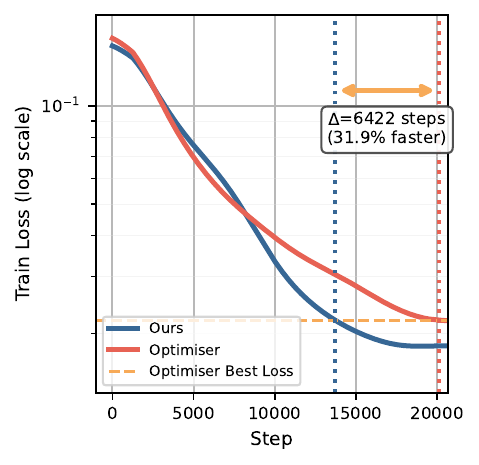}
    \end{subfigure}

    \caption{Results for FCN-dropout trained with AdamW on MNIST. The parameter-only baseline fails to complete training due to numerical instability.}
    \label{fig:mnist_dropout_adamW_new}
\end{figure}
\begin{figure}[h]
    \centering

    \begin{subfigure}{0.23\textwidth}
        \centering
        \includegraphics[width=\linewidth]{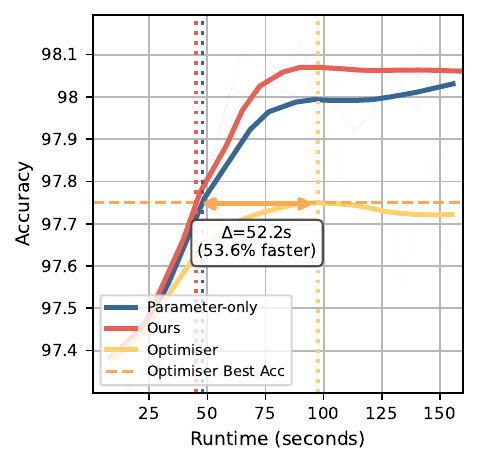}
    \end{subfigure}
    \hfill
    \begin{subfigure}{0.23\textwidth}
        \centering
        \includegraphics[width=\linewidth]{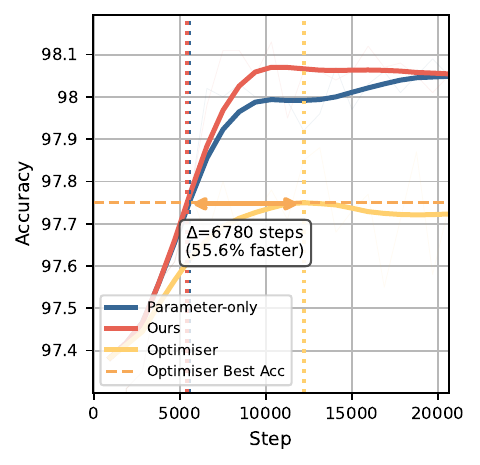}
    \end{subfigure}
    \hfill
    \begin{subfigure}{0.23\textwidth}
        \centering
        \includegraphics[width=\linewidth]{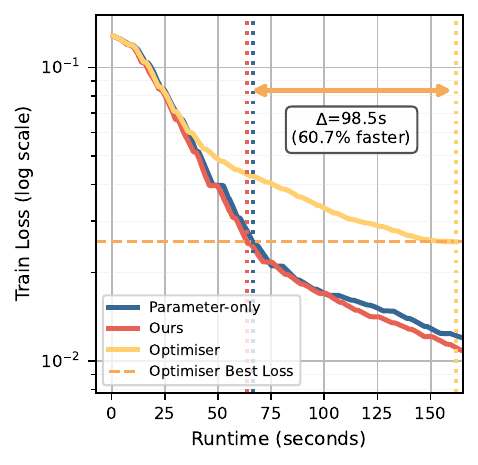}
    \end{subfigure}
    \hfill
    \begin{subfigure}{0.23\textwidth}
        \centering
        \includegraphics[width=\linewidth]{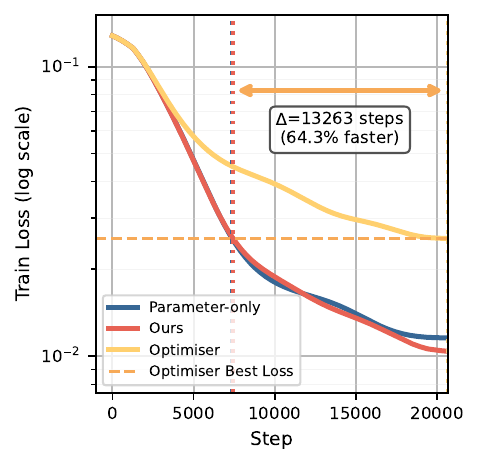}
    \end{subfigure}

    \caption{Result for FCN-dropout trained with Adadelta on MNIST.}
    \label{fig:mnist_dropout_adadelta}
\end{figure}

\begin{figure}[h]
    \centering

    \begin{subfigure}{0.23\textwidth}
        \centering
        \includegraphics[width=\linewidth]{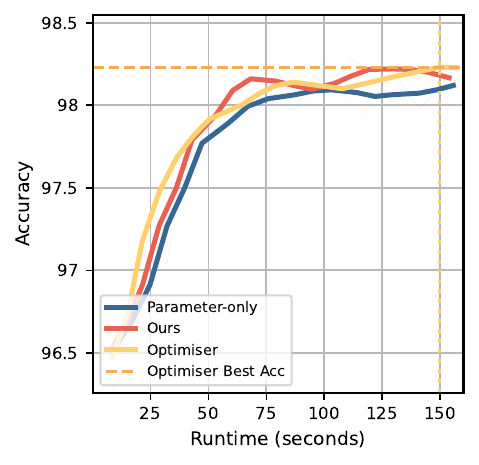}
    \end{subfigure}
    \hfill
    \begin{subfigure}{0.23\textwidth}
        \centering
        \includegraphics[width=\linewidth]{img/MNIST_FCN_SGD/test_accuracy_runtime.pdf}
    \end{subfigure}
    \hfill
    \begin{subfigure}{0.23\textwidth}
        \centering
        \includegraphics[width=\linewidth]{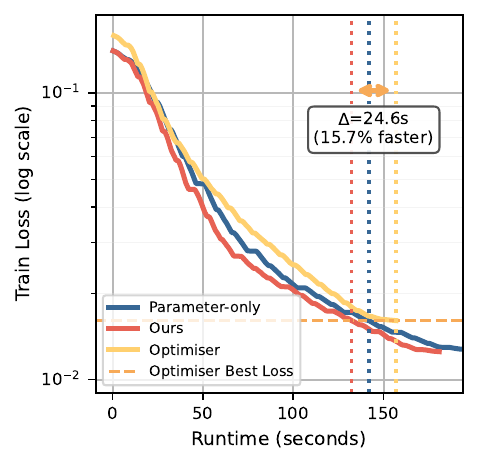}
    \end{subfigure}
    \hfill
    \begin{subfigure}{0.23\textwidth}
        \centering
        \includegraphics[width=\linewidth]{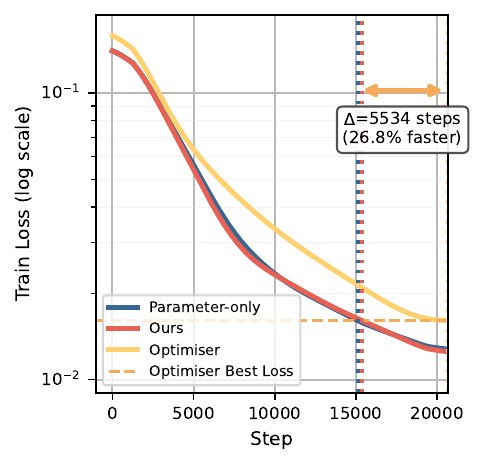}
    \end{subfigure}

    \caption{Result for FCN model trained with SGD on MNIST.}
    \label{fig:mnist_fcn_SGD}
\end{figure}

\begin{figure}[H]
    \centering

    \begin{subfigure}{0.23\textwidth}
        \centering
        \includegraphics[width=\linewidth]{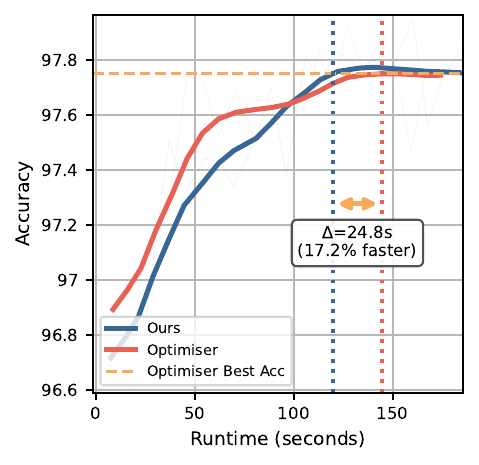}
    \end{subfigure}
    \hfill
    \begin{subfigure}{0.23\textwidth}
        \centering
        \includegraphics[width=\linewidth]{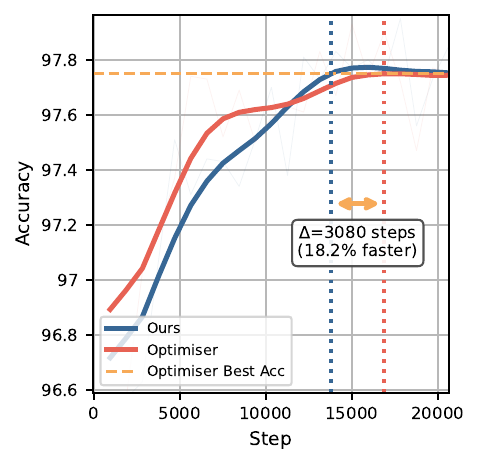}
    \end{subfigure}
    \hfill
    \begin{subfigure}{0.23\textwidth}
        \centering
        \includegraphics[width=\linewidth]{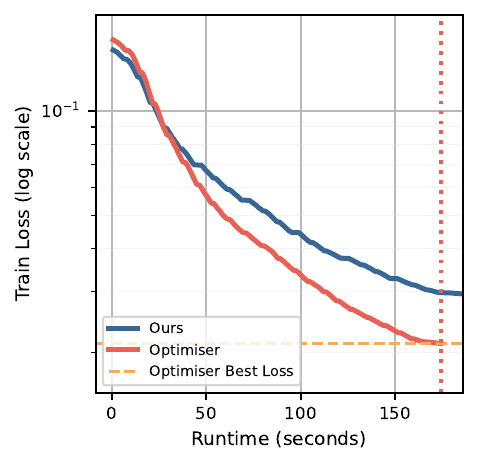}
    \end{subfigure}
    \hfill
    \begin{subfigure}{0.23\textwidth}
        \centering
        \includegraphics[width=\linewidth]{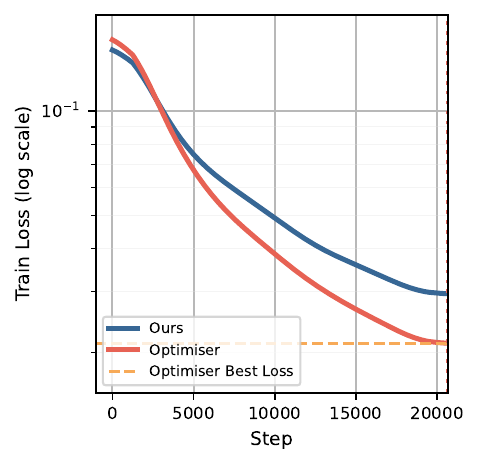}
    \end{subfigure}

    \caption{Result for FCN model trained with Adam on MNIST. The parameter-only baseline fails to complete training due to numerical instability.}
    \label{fig:mnist_fcn_adam}
\end{figure}

\begin{figure}[H]
    \centering

    \begin{subfigure}{0.23\textwidth}
        \centering
        \includegraphics[width=\linewidth]{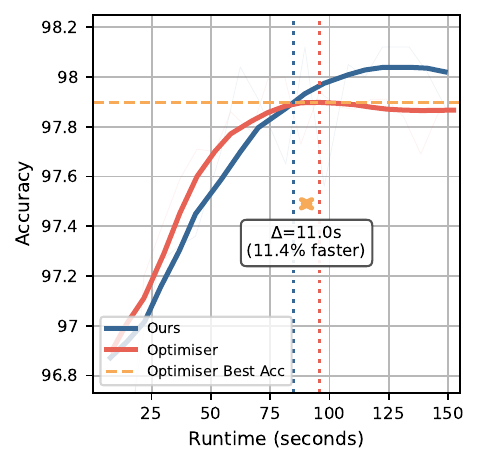}
    \end{subfigure}
    \hfill
    \begin{subfigure}{0.23\textwidth}
        \centering
        \includegraphics[width=\linewidth]{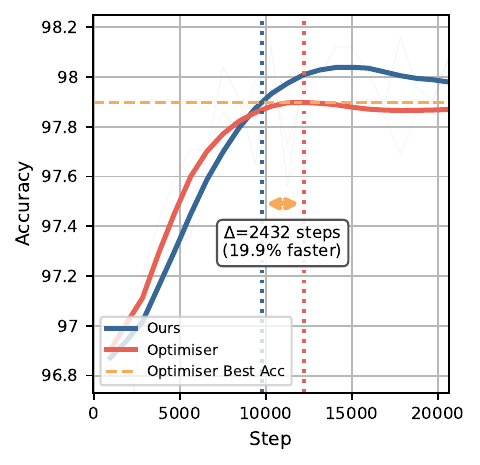}
    \end{subfigure}
    \hfill
    \begin{subfigure}{0.23\textwidth}
        \centering
        \includegraphics[width=\linewidth]{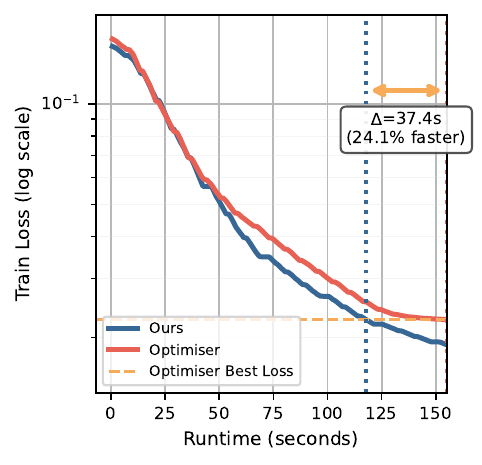}
    \end{subfigure}
    \hfill
    \begin{subfigure}{0.23\textwidth}
        \centering
        \includegraphics[width=\linewidth]{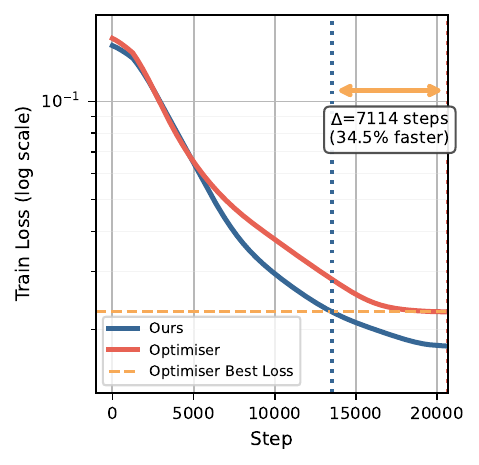}
    \end{subfigure}

    \caption{Result for FCN model trained with AdamW on MNIST. The parameter-only baseline fails to complete training due to numerical instability.}
    \label{fig:mnist_fcn_adamW}
\end{figure}

\begin{figure}[H]
    \centering

    \begin{subfigure}{0.24\textwidth}
        \centering
        \includegraphics[width=\linewidth]{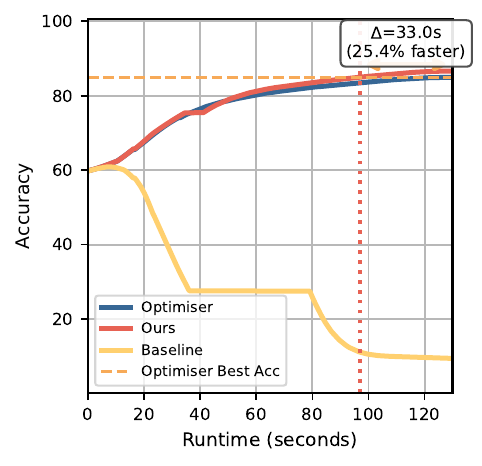}
    \end{subfigure}
    \hfill
    \begin{subfigure}{0.24\textwidth}
        \centering
        \includegraphics[width=\linewidth]{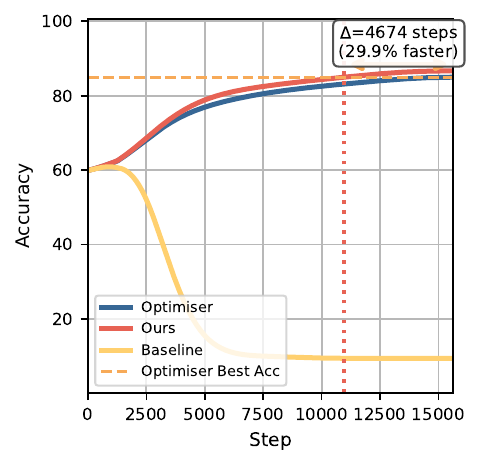}
    \end{subfigure}
    \hfill
    \begin{subfigure}{0.24\textwidth}
        \centering
        \includegraphics[width=\linewidth]{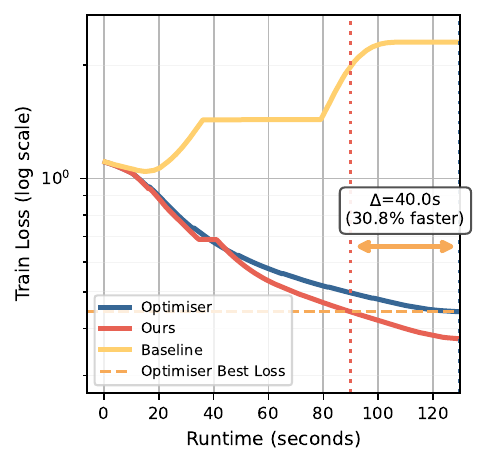}
    \end{subfigure}
    \hfill
    \begin{subfigure}{0.24\textwidth}
        \centering
        \includegraphics[width=\linewidth]{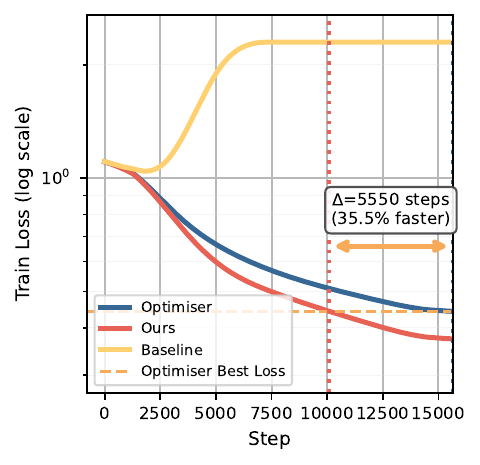}
    \end{subfigure}
    \caption{Result of using AlexNet model with Adam for CIFAR-10 dataset.}

    \label{fig:cifar}
\end{figure}

% \begin{figure}[H]
%     \centering

%     \begin{subfigure}{0.24\textwidth}
%         \centering
%         \includegraphics[width=\linewidth]{img/Alex_f/CIFAR_FCN_loss_run_time.pdf}
%     \end{subfigure}
%     \hfill
%     \begin{subfigure}{0.24\textwidth}
%         \centering
%         \includegraphics[width=\linewidth]{img/Alex_f/loss_comparison_CIFAR_FCN_step.pdf}
%     \end{subfigure}
%     \hfill
%     \begin{subfigure}{0.24\textwidth}
%         \centering
%         \includegraphics[width=\linewidth]{img/Alex_f/loss_comparison_three_acc_runtime.pdf}
%     \end{subfigure}
%     \hfill
%     \begin{subfigure}{0.24\textwidth}
%         \centering
%         \includegraphics[width=\linewidth]{img/Alex_f/loss_comparison_three_acc_step.pdf}
%     \end{subfigure}
%     \caption{Result of using Fully Convolutional network model with Adam for CIFAR-10 dataset.}

%     \label{fig:cifar10 fcn}
% \end{figure}
%%%%%%%%%%%%%%%%%%%%%%%%%%%%%%%%%%%%%%%%%%%%%%%%%%%%%%%%%%%%

\newpage

\end{document}